\documentclass[journal]{IEEEtran}
\usepackage{amsmath,amsfonts}
\usepackage{graphicx}
\usepackage{cite}
\usepackage{url}
\usepackage{booktabs,tabularx,array}
\usepackage[hidelinks]{hyperref}
\begin{document}
\bstctlcite{IEEEexample:BSTcontrol}

\title{FRAC: Global--Local Evidence Fusion With Relation-Aware Signed Residual Correction for Low-Altitude Referring Remote Sensing Image Segmentation}

\author{Huaiyuan~Peng, Bimei~Wang, Jingwen~Zhao, and Wenjun~Ma%
\thanks{This work was supported in part by the National Natural Science Foundation of China under Grant 62606208 and in part by the Supercomputing Center of Lanzhou University.}%
\thanks{Huaiyuan Peng, Bimei Wang, Jingwen Zhao, and Wenjun Ma are with the School of Information Science and Engineering, Lanzhou University, Lanzhou 730000, China. Corresponding author: Bimei Wang (e-mail: \mbox{wangbimei@lzu.edu.cn}).}}

\maketitle

\begin{abstract}
Referring remote sensing image segmentation in low-altitude drone imagery requires both scene-level disambiguation and fine boundary delineation under small targets, oblique viewpoints, and cluttered backgrounds. Whole-image inference preserves global context but blurs the contours of small targets; crop-based inference sharpens local structure at the risk of contextual drift. However, even spatially adaptive global--local fusion remains a pointwise convex combination and cannot correct shared errors, where all predictions fall on the wrong side of the decision threshold. To address this limitation, we propose Fusion with Relation-Aware Correction (FRAC), a two-stage framework that decouples global--local evidence integration from residual error correction while adding only 1.37M parameters to a frozen foundation model. First, to reconcile the context--resolution trade-off, an adaptive evidence fusion stage reuses cropped visual features within a prediction-guided region of interest to generate three semantically conditioned mask hypotheses. These hypotheses are fused with the whole-image prediction through pixel-wise weighting and multi-level acceptance gating to build a reliable fusion anchor. Second, to repair shared errors beyond the convex hull, a relation-aware signed residual correction stage encodes anchor-relative deviations together with directional and absolute inter-candidate conflicts, predicting gated signed logit-space updates for bidirectional foreground recovery and false-positive suppression. On DRSeg and RIS-LAD, FRAC achieves state-of-the-art results, reaching 79.82\% generalized and 76.88\% cumulative intersection-over-union (IoU) on DRSeg, and 55.04\% mean and 58.41\% overall IoU on RIS-LAD. Compared with matched global baselines, FRAC improves instance-level IoU by 2.10\% and 2.49\%, and raises precision at an IoU threshold of 0.9 by 7.26\% and 10.72\%, respectively. The code is publicly available at \url{https://github.com/phy709/FRAC}.
\end{abstract}


\section{Introduction}
\label{sec:introduction}
\IEEEPARstart{R}{eferring} remote sensing image segmentation (RRSIS) seeks to delineate, at the pixel level, a target specified by a natural-language expression in overhead or aerial imagery \cite{yuan2024rrsis}. By grounding individual referents through appearance attributes, spatial relations, and functional roles rather than predefined semantic categories, RRSIS provides a flexible interface for fine-grained scene interpretation in applications such as urban traffic monitoring, infrastructure inspection, and emergency response \cite{huang2020cmpc,ke2026pixdlm}. These capabilities are especially valuable, yet challenging, in low-altitude drone scenes, where small targets, oblique viewpoints, partial occlusion, shadows, and dense same-category distractors simultaneously require contextual disambiguation and accurate boundary delineation \cite{ye2026rislad,ke2026pixdlm}.

\begin{figure*}[!t]
    \centering
    \includegraphics[width=\textwidth]{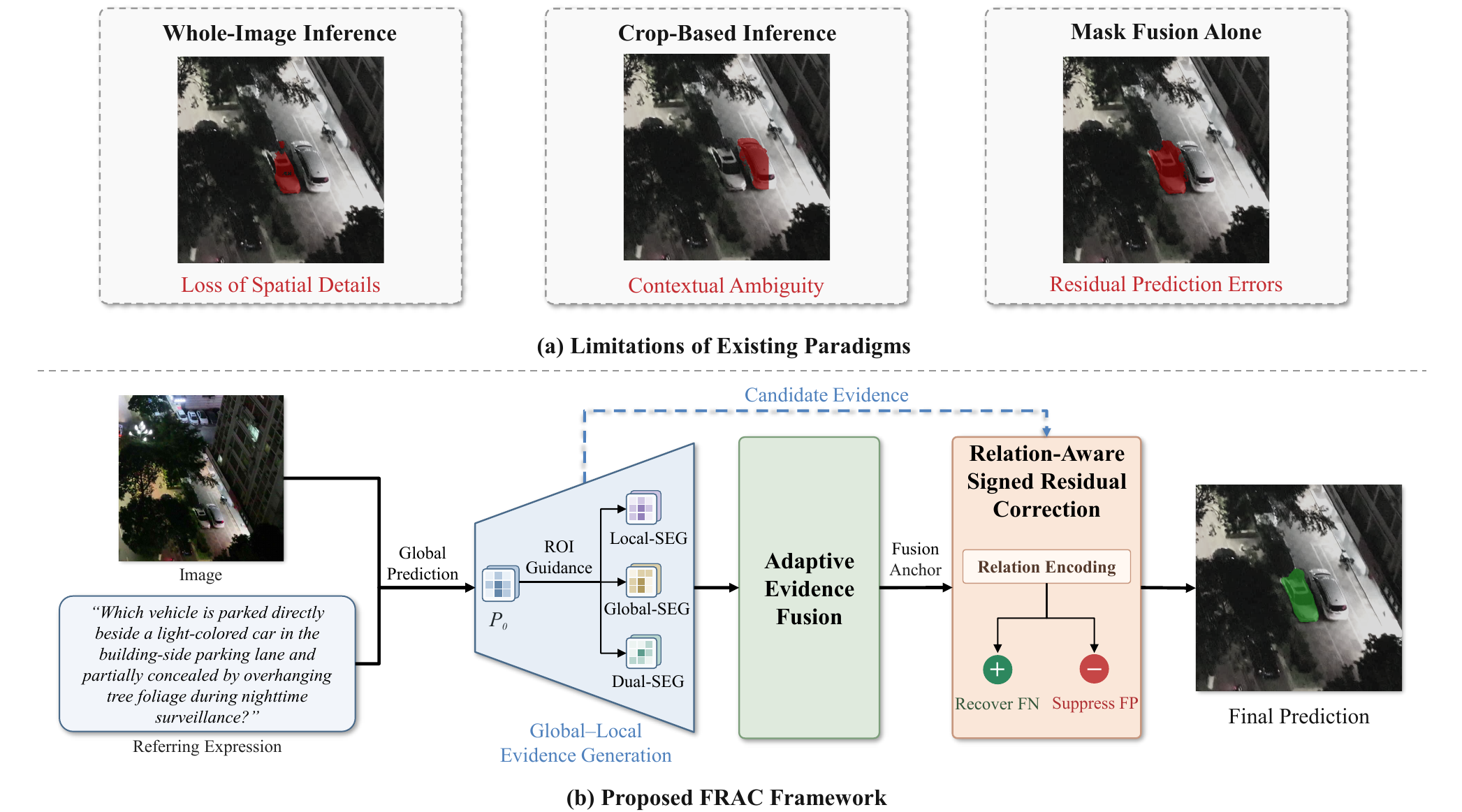}
    \caption{Motivation of FRAC. (a) Whole-image inference may blur small-target details, crop-based inference may suffer from contextual ambiguity among similar instances, and mask fusion alone (a pointwise convex combination) retains shared prediction errors. (b) FRAC integrates global--local evidence within a prediction-guided region of interest (ROI) and applies relation-aware signed residual correction to enable bidirectional false-negative (FN) recovery and false-positive (FP) suppression. Red overlays in (a) denote predictions from whole-image inference, crop-based inference, and mask fusion alone, whereas the green overlay in (b) denotes the final prediction of FRAC.}
    \label{fig:frac_motivation}
\end{figure*}

Existing work has advanced language-guided segmentation along two main lines. The first line relies on whole-image inference, spanning language-conditioned visual encoders \cite{yang2022lavt,yuan2024rrsis}, scale-aware cross-modal transformers \cite{liu2024rmsin,lei2025fianet,liu2025cadformer}, foundation-model adaptations built on Contrastive Language--Image Pre-training (CLIP) \cite{radford2021clip}, the Segment Anything Model (SAM) \cite{kirillov2023sam}, and multimodal large language models (MLLMs) \cite{lai2024lisa,yuan2025sa2va,ke2026pixdlm,chen2025rsrefseg}, as well as localization-guided pipelines such as Locate Then Segment \cite{jing2021locate} and RSRefSeg~2 \cite{chen2026rsrefseg2}. Whole-image inference preserves scene-level context for disambiguation, but input resizing compresses small aerial targets and blurs fine boundaries. The second line uses high-resolution crop-based or local-proposal observations to recover fine spatial detail, as in collaborative global--local networks \cite{chen2019glnet,huynh2021magnet} and zero-shot global--local proposal scoring \cite{yu2023globallocal,liu2025hybrid}. Direct crop-based prediction, however, discards surrounding landmarks and may drift toward similar distractors; proposal scoring only re-ranks fixed candidate masks without refining pixel boundaries; and single-pass uncertainty-driven refinement \cite{sun2026crobimu} modulates internal decoder features from coarse unsigned risk scores without high-resolution local observations or directional error cues.

Explicitly combining whole-image and high-resolution crop-based predictions addresses this context--resolution trade-off, yet existing global--local evidence integration still has two fundamental limitations. First, when global and local predictions disagree, neither view is uniformly reliable. As illustrated in Fig.~\ref{fig:frac_motivation}(a), whole-image inference retains surrounding landmarks that disambiguate the referent but blurs fine contours, whereas crop-based inference sharpens local structures at the risk of contextual drift. Prior studies integrate such cues through multiscale feature interaction \cite{mi2025glmsin}, dual-branch global--local crop fusion \cite{chen2019glnet,huynh2021magnet}, global--local proposal re-ranking \cite{yu2023globallocal,liu2025hybrid}, or cascade mask refinement \cite{cheng2020cascadepsp}. Feature-level interaction, however, remains constrained by resized whole-image inputs; proposal scoring leaves fixed mask boundaries unchanged; and unselective local fusion degrades under noisy crops.

Second, even spatially adaptive weighting or gating across global and local probability maps remains a pointwise convex combination: each fused pixel probability is strictly bounded between the minimum and maximum responses of the input candidates. When shadows, occlusion, or blurred edges push all available hypotheses onto the same wrong side of the decision threshold (a failure mode termed shared errors), no convex combination can reverse the pixel decision. Overcoming these two limitations motivates decoupling \emph{global--local evidence integration}, which reconciles complementary global and crop-based probability maps, from \emph{signed residual correction}, which revises remaining consensus errors beyond the convex candidate range.

Motivated by this principle, we propose Fusion with Relation-Aware Correction (FRAC), a lightweight two-stage refinement framework built on a frozen vision--language foundation model for low-altitude RRSIS, as illustrated in Fig.~\ref{fig:frac_motivation}(b). From the whole-image probability map and global semantic embedding, FRAC localizes a target-centered region of interest (ROI) for high-resolution re-observation. Within this ROI, the shared frozen backbone generates three semantically conditioned soft-mask hypotheses under local-language, global-semantic, and joint global--local guidance, and reuses crop visual features to avoid redundant multimodal encoding. An adaptive fusion stage first estimates pixel-wise candidate weights and a joint pixel- and sample-level acceptance gate, incorporating local spatial details while retaining the global estimate as a reference. Taking the fused prediction as an anchor, a subsequent correction stage encodes anchor-relative deviations together with directional and absolute inter-candidate conflicts, combined with visual and semantic cues. From these structured relations, it predicts decoupled sign and magnitude gates to apply logit-space residual updates. Regulated by anchor-protection and boundary supervision, both stages concentrate refinement within the predicted ROI and preserve global predictions elsewhere, adding only 1.37M parameters in total.

We summarize the main contributions of this work as follows:
\begin{enumerate}
\item To resolve the context--resolution trade-off and break the upper bound of convex mask fusion, we propose FRAC, a lightweight two-stage refinement framework that decouples global--local evidence integration from logit-space residual correction atop a frozen foundation model (adding only 1.37M parameters).
\item To suppress contextual drift in cropped views without redundant multimodal encoding, we develop a spatially adaptive evidence fusion module over three semantically conditioned ROI hypotheses that reuse cached crop features. Pixel-wise weighting is combined with joint pixel- and sample-level acceptance gating to build a reliable fusion anchor.
\item To repair shared errors that convex fusion cannot reach and to sharpen fine contours, we introduce relation-aware signed residual correction, which explicitly models anchor-relative deviations together with directional and absolute inter-candidate conflicts to guide spatially selective logit updates.
\end{enumerate}
Experiments on two low-altitude unmanned aerial vehicle (UAV) benchmarks, DRSeg and RIS-LAD, achieve state-of-the-art performance on both datasets. Diagnostic analyses further show that explicit relation modeling and signed correction effectively repair shared errors and produce high-overlap masks.

\section{Related Work}
\label{sec:relatedwork}

\subsection{Referring and Reasoning Remote Sensing Segmentation}

Early referring image segmentation (RIS) methods learn language-conditioned visual representations through cross-modal attention and progressive alignment \cite{ding2021vlt,wang2022cris}. Representative frameworks inject linguistic cues into intermediate visual transformer stages \cite{yang2022lavt} or enhance image--text correspondence through adaptive selection and context-aware text modeling \cite{yue2024asda,nguyen2025vatex}. Extending RIS to remote sensing imagery introduces substantial scale variation, arbitrary orientations, and densely scattered targets \cite{yuan2024rrsis,liu2024rmsin,zhang2026stdnet}. RRSIS~\cite{yuan2024rrsis} established the RefSegRS benchmark and introduced Language-Guided Cross-Scale Enhancement (LGCE) to fuse deep and shallow visual features. Subsequent overhead RRSIS models have investigated scale-aware rotated interaction in RMSIN \cite{liu2024rmsin}, semantic decomposition of object and spatial cues in FIANet \cite{lei2025fianet}, scale-wise and bidirectional cross-modal interaction in SBANet \cite{li2025sbanet} and CroBIM \cite{dong2026crobim}, and text-enhanced mask decoding in CADFormer \cite{liu2025cadformer}.

Recent MLLMs and promptable foundation models have expanded language-guided segmentation from explicit referring phrases to implicit reasoning queries. General-domain foundation frameworks have progressed from latent $[\mathrm{SEG}]$-token grounding in LISA \cite{lai2024lisa}, PixelLM \cite{ren2024pixellm}, and Sa2VA \cite{yuan2025sa2va} to discrete mask tokenization in SAMTok \cite{zhou2026samtok} and concept-promptable decoding in SAM~3 \cite{carion2026sam3}. Building on these advances, remote sensing adaptations have explored geospatial pixel reasoning in SegEarth-R1 \cite{li2025segearth}, scale-aware prompting in ReSaP \cite{lv2026resap}, and fine-grained intra-token mask modeling in FIRM \cite{tang2026firm}. Benchmarks have likewise progressed from nadir overhead views to oblique UAV scenes. SAARN~\cite{ye2026rislad} was introduced alongside the RIS-LAD benchmark to mitigate category and object drift in low-altitude drone imagery; subsequent works have explored multi-task decoupling in DeCo \cite{lu2026deco} and generative-editor verification in DroneSegEdit \cite{chen2026dronesegedit}. In parallel, PixDLM \cite{ke2026pixdlm} established DRSeg for spatial, attribute, and scene-level UAV reasoning segmentation. Despite the strong semantic reasoning of MLLMs and cross-modal transformers, whole-image visual encoding still compresses small oblique targets during input resizing, which motivates explicit coordination between scene-level context and high-resolution local evidence.

\subsection{Global--Local Representation and Localization-Guided Segmentation}

Global scene context and local target appearance provide complementary cues: the former distinguishes similar instances through surrounding landmarks, whereas the latter supports detailed boundary delineation \cite{mi2025glmsin,zhang2026stdnet}. Existing approaches exploit this division at different pipeline stages. Localization-guided networks such as Locate Then Segment \cite{jing2021locate} predict a language-conditioned position prior to guide subsequent feature segmentation. In zero-shot RIS, global--local proposal-scoring methods combine cropped or foreground-masked visual tokens with global contextual tokens in CLIP space \cite{yu2023globallocal,liu2025hybrid}. Specifically, Hybrid Global--Local avoids image cropping and re-ranks frozen SAM proposals using masked features together with relational, coherence, and positional cues \cite{liu2025hybrid}. Because proposal-scoring pipelines output a scalar score per fixed class-agnostic mask, they cannot refine fragmented or over-smoothed boundaries at the pixel level.

Foundation-model-based remote sensing pipelines instead couple semantic grounding with prompt-driven decoding \cite{chen2024rsprompter}. RSRefSeg introduces an attention prompter that derives sparse SAM prompts from sentence- and token-level CLIP activations and dense prompts from sentence-level semantics \cite{chen2025rsrefseg}, whereas RSRefSeg~2 decouples coarse localization from whole-image SAM refinement through orthogonal semantic subspaces and a cascaded second-order referring prompter \cite{chen2026rsrefseg2}. Although effective on nadir benchmarks, such unidirectional prompt streams decode a single whole-image mask without zoomed-in local re-observation or cross-view reconciliation when global and local cues disagree. Rather than re-scoring fixed proposals or transmitting a single prompt stream, FRAC integrates global and local evidence at the dense prediction level, generating three semantically conditioned ROI hypotheses with a shared frozen backbone and fusing them with the whole-image probability map through multi-level adaptive gating.

\subsection{Relation-Aware Reasoning and Mask Refinement}

Mask and boundary refinement has been widely studied to recover fine structural details lost in coarse predictions. General segmentation frameworks refine uncertain boundary points iteratively (e.g., PointRend \cite{kirillov2020pointrend}) or perform class-agnostic global-to-local post-processing (e.g., CascadePSP \cite{cheng2020cascadepsp}). In remote sensing segmentation, recent methods have introduced permutohedral bilateral filtering for edge-precise delineation \cite{jiao2024permutohedral}, boundary-aware attention fusion in BaAFN \cite{chen2025baafn}, and instruction- and quality-guided latent flow refinement of binary geo-entity masks \cite{yang2026expert}. However, refining a single coarse mask or feature stream without explicit cross-hypothesis reasoning cannot resolve referential conflicts between global context and local crops. Conversely, relational referring methods such as multimodal entity graph reasoning in CMPC \cite{huang2020cmpc} and pairwise geometric-predicate scoring in Hybrid Global--Local \cite{liu2025hybrid} model \emph{inter-object} relationships among scene entities rather than \emph{intra-target} relationships across competing mask hypotheses. Closer to our setting, CroBIM-U \cite{sun2026crobimu} learns pixel-wise referring uncertainty from visual--textual tokens through online error-consistency supervision and applies a soft spatial gate to modulate cross-modal fusion and internal decoder logit residuals.

While effective inside white-box encoder--decoder architectures, single-pass uncertainty estimation produces a coarse unsigned risk map without acquiring higher-resolution local observations or specifying whether uncertain pixels require foreground recovery or false-positive (FP) suppression. FRAC differs in both evidence structure and operating regime. Built on probability outputs and projected semantic embeddings of a frozen foundation model, it explicitly encodes pixel-wise anchor-relative deviations together with directional and absolute inter-candidate conflicts across aligned global and high-resolution local hypotheses. Coupled with decoupled sign and magnitude gating and anchor-protection supervision, these structured prediction relationships guide logit-space residual updates on a post-fusion probability anchor, enabling shared-error recovery and fine-grained boundary delineation beyond the convex candidate range.

\section{Methodology}
\label{sec:methodology}

\subsection{Framework Overview}
\label{subsec:framework}

\begin{figure*}[!t]
    \centering
    \includegraphics[width=\textwidth]{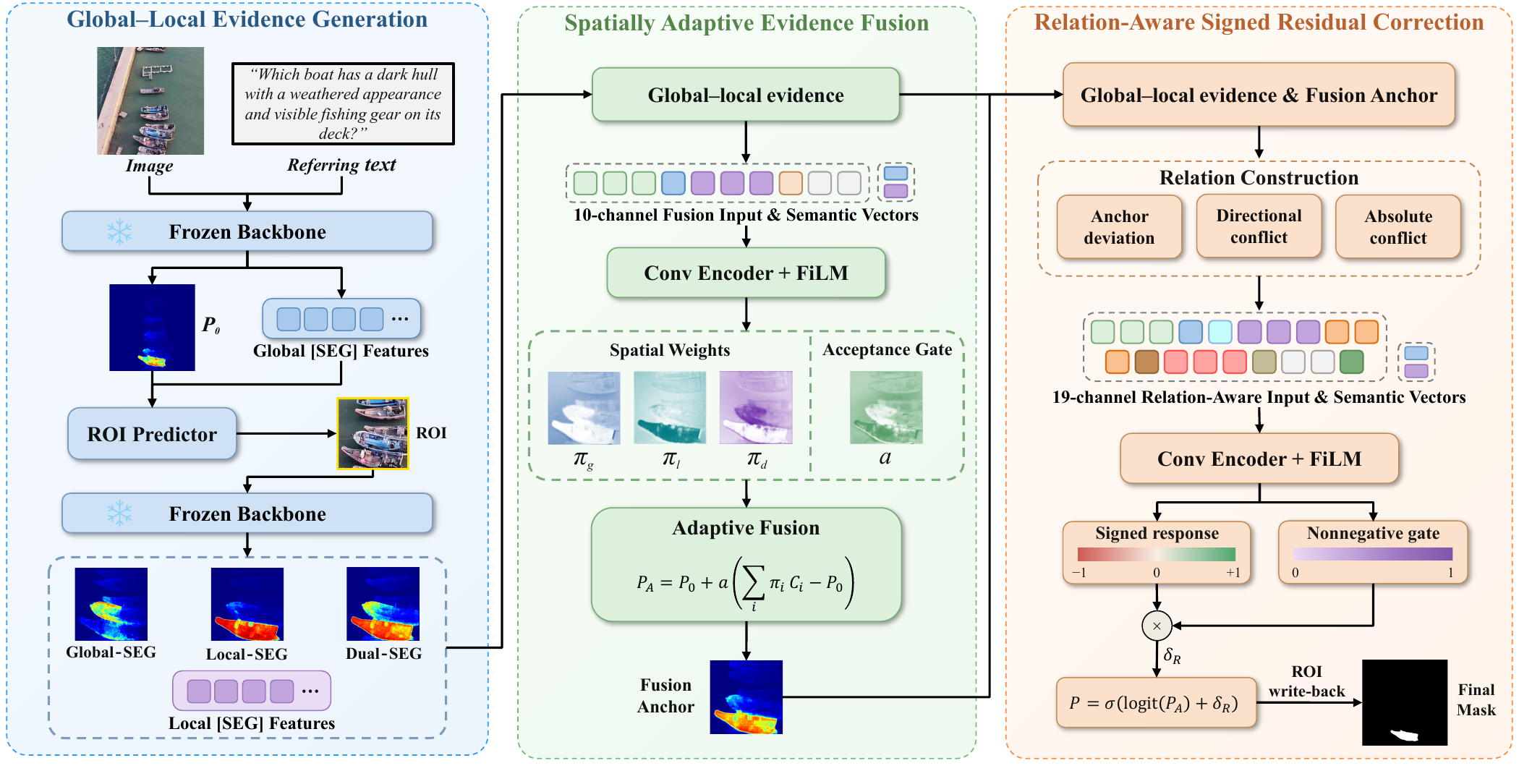}
    \caption{Overall architecture of FRAC. Guided by the whole-image prediction and global semantics, a lightweight predictor localizes a target-centered ROI, where the shared frozen backbone generates three mask hypotheses under global, local, and joint semantic conditions while reusing crop visual features. Spatially adaptive evidence fusion integrates these hypotheses with the whole-image prediction through pixel-wise weighting and joint pixel- and sample-level acceptance gating. Relation-aware signed residual correction encodes anchor-relative deviations together with directional and absolute inter-candidate conflicts to predict a gated signed logit update beyond convex fusion, while preserving the whole-image prediction outside the ROI.}
    \label{fig:frac_framework}
\end{figure*}

Given a low-altitude remote sensing image $I\in\mathbb{R}^{H\times W\times3}$ and a referring expression $q$, our goal is to predict a binary mask $\hat{Y}\in\{0,1\}^{H\times W}$ approximating the ground-truth target mask $Y\in\{0,1\}^{H\times W}$. As illustrated in Fig.~\ref{fig:frac_framework}, FRAC decomposes mask refinement into spatially adaptive evidence fusion and relation-aware signed residual correction: the former reconciles complementary global and local probability estimates within a predicted ROI, whereas the latter revises errors remaining in their convex fusion anchor through structured hypothesis relations. Formally, we organize the complete inference pipeline into five steps as
\begin{equation}
\begin{aligned}
(P_0,T_g)&=\Phi_{\mathrm{global}}(I,q),\\
\Omega&=\Phi_{\mathrm{roi}}(I,P_0,t_g),\\
(\mathcal{C}_{\Omega},T_l)&=\Phi_{\mathrm{hyp}}(I_{\Omega},q,T_g),\\
(P_A,a_s)&=\Phi_{\mathrm{fusion}}(I_{\Omega},P_0,\mathcal{C}_{\Omega},t_g,t_l),\\
P&=\Phi_{\mathrm{corr}}(I_{\Omega},P_0,P_A,\mathcal{C}_{\Omega},t_g,t_l,a_s),
\end{aligned}
\label{eq:frac_pipeline}
\end{equation}
where $\Phi_{\mathrm{global}}$, $\Phi_{\mathrm{roi}}$, $\Phi_{\mathrm{hyp}}$, $\Phi_{\mathrm{fusion}}$, and $\Phi_{\mathrm{corr}}$ denote the whole-image grounding, ROI localization, local hypothesis generation, adaptive evidence fusion, and signed residual correction modules, respectively. Here, $P_0\in[0,1]^{H\times W}$ and $T_g\in\mathbb{R}^{K_g\times256}$ denote the whole-image foreground probability map and $K_g$ projected global $[\mathrm{SEG}]$ embeddings, $\Omega$ is the predicted square ROI with native-resolution cropped image patch $I_{\Omega}$, and $\mathcal{C}_{\Omega}=\{C_g,C_l,C_d\}$ and $T_l\in\mathbb{R}^{K_l\times256}$ denote the three native-resolution ROI probability hypotheses, conditioned on global ($g$), local ($l$), and joint dual ($d$) semantics, respectively, together with $K_l$ projected local $[\mathrm{SEG}]$ embeddings. Moreover, $t_g,t_l\in\mathbb{R}^{256}$ are the mean-pooled vectors of $T_g$ and $T_l$, $P_A$ and $a_s\in[0,1]$ are the fusion anchor and sample-level acceptance gate, and $P\in[0,1]^{H\times W}$ is the refined probability map. Refinement focuses within $\Omega$, with $P_A(x)=P(x)=P_0(x)$ for any spatial pixel location $x\notin\Omega$. The final binary prediction is $\hat{Y}(x)=\mathbb{I}[P(x)\geq0.5]$, where $\mathbb{I}[\cdot]$ is the indicator function.

\emph{Foundation-Model Grounding.} We instantiate $\Phi_{\mathrm{global}}$ and $\Phi_{\mathrm{hyp}}$ with a benchmark-adapted, frozen Sa2VA-Qwen3-VL-4B-SAM3 model~\cite{yuan2025sa2va,bai2025qwen3vl,carion2026sam3}, which follows a decoupled architecture pairing Qwen3-VL-4B-Instruct with the promptable visual segmentation (PVS) vision backbone and mask decoder of SAM~3. Given an image and expression, Qwen3-VL autoregressively emits a $[\mathrm{SEG}]$ token; its final-layer hidden state is projected by a two-layer multilayer perceptron (MLP) into a 256-dimensional sparse prompt embedding that conditions the SAM~3 mask decoder. Representing prompts as token sets ($T_g,T_l$) unifies standard single-token grounding with multi-token outputs. Whole-image inference produces $P_0$ and $T_g$, supplying coarse spatial cues and scene-level target semantics for subsequent local refinement.

\emph{Prediction-Guided ROI Localization.} To focus local computation on fine target structures, $\Phi_{\mathrm{roi}}$ employs a lightweight encoder--decoder taking the resized RGB image and $P_0$ as a four-channel input. Three downsampling stages extract 32-, 64-, and 96-channel features, with the bottleneck modulated by $t_g$ through feature-wise linear modulation (FiLM)~\cite{perez2018film}. Two skip-connected upsampling stages then recover a $128\times128$ feature grid. Separate convolutional heads predict center logits $H_c\in\mathbb{R}^{128\times128}$ and scale logits $V\in\mathbb{R}^{128\times128}$. Let $(r^*,c^*)=\arg\max_{r,c\in\{0,\dots,127\}}H_c(r,c)$ and $m=\min(H,W)$. The square ROI center and side length are decoded as
\begin{equation}
\begin{aligned}
(x_c,y_c)&=\left(\frac{c^*+0.5}{128}W,\frac{r^*+0.5}{128}H\right),\\
L&=m[\rho+(1-\rho)\sigma(V(r^*,c^*))],\\
\rho&=\min(1,L_{\min}/m),
\end{aligned}
\label{eq:roi_decode}
\end{equation}
where $\sigma(z)=(1+e^{-z})^{-1}$ denotes the logistic sigmoid function, $\rho\in(0,1]$ is the minimum relative ROI scale, and $L_{\min}$ is the minimum ROI side length (set to $L_{\min}=160$ pixels so that tiny targets retain sufficient surrounding context to avoid contextual drift, while staying close to the subsequent $192\times192$ refinement grid to prevent excessive upsampling blur). The resulting ROI is rounded to integer pixel coordinates and clipped to the image bounds to define $\Omega$. During training, the target bounding-box center defines a size-adapted normalized Gaussian heatmap $G$, while the scale target $v^*\in[0,1]$ corresponds to twice the longer bounding-box side, clipped to $[\rho m,m]$ and linearly normalized. The localization loss is
\begin{equation}
\begin{aligned}
\mathcal{L}_{\mathrm{ROI}}={}&D_{\mathrm{KL}}(G\|\operatorname{softmax}(H_c))\\
&+\lambda_{\mathrm{scale}}\operatorname{SmoothL1}(\hat{v},v^*),
\end{aligned}
\label{eq:roi_loss}
\end{equation}
where $D_{\mathrm{KL}}$ is the Kullback--Leibler (KL) divergence with spatial softmax over the $128\times128$ grid, $\hat{v}$ is obtained by bilinearly sampling $V$ at the target center followed by sigmoid activation, and $\lambda_{\mathrm{scale}}=2$ balances the scale regression term against the heatmap KL divergence.

\subsection{Spatially Adaptive Global--Local Evidence Fusion}
\label{subsec:evidence_fusion}

\emph{Semantic Hypothesis Generation.} Whole-image inference preserves scene-level context for referent disambiguation, whereas crop-based inference resolves fine local structures. To capture both cues without training separate segmentation backbones, $\Phi_{\mathrm{hyp}}$ generates three spatially aligned hypotheses within $\Omega$ under distinct semantic conditions. Running Qwen3-VL and SAM~3 on $(I_{\Omega},q)$ produces the Local-SEG probability map $C_l$, local embeddings $T_l$, and cached SAM~3 crop visual features. Reusing these crop visual features without additional multimodal encoding, we condition the frozen SAM~3 mask decoder on $T_g$ to obtain the Global-SEG map $C_g$, and on a synthesized embedding $t_d$ to obtain the Dual-SEG map $C_d$.

Specifically, let $t_k=\operatorname{mean}(T_k)$ for $k\in\{g,l\}$. When both semantic vectors are nonempty, we normalize each vector to a unit direction $u_k$, form their normalized bisector direction $u_d$, and rescale it by half of their mean $\ell_2$ norm to obtain a conservative prompt magnitude for the synthesized dual-branch embedding, formulated as
\begin{equation}
\begin{aligned}
u_k&=\frac{t_k}{\max(\lVert t_k\rVert_2,\epsilon)},\quad k\in\{g,l\},\\
u_d&=\frac{u_g+u_l}{\max(\lVert u_g+u_l\rVert_2,\epsilon)},\quad
t_d=\frac{\lVert t_g\rVert_2+\lVert t_l\rVert_2}{4}\,u_d,
\end{aligned}
\label{eq:dual_seg}
\end{equation}
where $\epsilon=10^{-6}$ ensures numerical stability. Normalizing $t_g$ and $t_l$ before combination balances directional contributions despite norm differences between global and local embeddings and avoids angle-dependent norm decay when $u_g$ and $u_l$ diverge. When a semantic branch produces no token, the available embedding is reused (or zero-initialized if both are empty). Sharing the same crop coordinates and visual features makes $\{C_g,C_l,C_d\}$ directly comparable pixel by pixel, while $t_g$ and $t_l$ provide semantic conditioning to both refinement stages.

\emph{Adaptive Evidence Fusion.} Because global and crop-based hypotheses vary spatially in reliability, fixed selection or uniform averaging may dilute accurate predictions. Let superscript $\Omega$ denote tensors cropped to $\Omega$ and bilinearly aligned on a $192\times192$ ROI grid. On this grid, the fusion network takes a 10-channel input comprising $I^{\Omega}$, $P_0^{\Omega}$, $\{C_g^{\Omega},C_l^{\Omega},C_d^{\Omega}\}$, a global--local disagreement map $D$, and normalized ROI spatial coordinates $X_c,Y_c\in[-1,1]^{192\times192}$, where
\begin{equation}
D(x)=\frac{1}{3}\sum_{i\in\{g,l,d\}}
  |C_i^{\Omega}(x)-P_0^{\Omega}(x)|.
\label{eq:fusion_disagreement}
\end{equation}
A 32-channel convolutional stem extracts fine spatial features, and a 64-channel half-resolution stage is modulated through FiLM using the concatenated semantic vector $[t_g;t_l]\in\mathbb{R}^{512}$ (where $[\cdot;\cdot]$ denotes channel-wise concatenation). Skip-connected upsampling recovers $192\times192$ features, from which convolutional heads predict three candidate logits, normalized via channel-wise softmax into spatial weights $\pi_i$, and a pixel-level sigmoid gate $a_p\in[0,1]^{192\times192}$, while a two-layer MLP on globally pooled half-resolution features predicts the sample-level sigmoid gate $a_s\in[0,1]$. Let $\mathcal{U}(\cdot)$ denote bilinear upsampling from the $192\times192$ grid to the native ROI resolution. Combining native-resolution probabilities within $\Omega$ produces the joint acceptance gate $a(x)$, the weighted local consensus $\bar{C}(x)$, and the fusion anchor $P_A(x)$ as
\begin{equation}
\begin{aligned}
a(x)&=\mathcal{U}(a_p)(x)\,a_s,\\
\bar{C}(x)&=\sum_{i\in\{g,l,d\}}\mathcal{U}(\pi_i)(x)\,C_i(x),\\
P_A(x)&=P_0(x)+a(x)[\bar{C}(x)-P_0(x)],\quad x\in\Omega.
\end{aligned}
\label{eq:fusion_fusion}
\end{equation}
Since $\sum_i\mathcal{U}(\pi_i)(x)=1$ and $a(x)\in[0,1]$, $P_A(x)$ is a pointwise convex combination of $\{P_0(x),C_g(x),C_l(x),C_d(x)\}$ that selectively incorporates high-resolution local details while retaining the global contextual reference. At the same time, its confinement to the convex hull of available estimates motivates a dedicated signed correction stage.

\emph{Fusion Objective.} With upstream modules frozen, $\Phi_{\mathrm{fusion}}$ is trained on the $192\times192$ ROI grid with binary cross-entropy ($\mathcal{L}_{\mathrm{BCE}}$) and soft Dice ($\mathcal{L}_{\mathrm{Dice}}$) losses between $P_A^{\Omega}$ and the area-downsampled ground-truth mask $Y^{\Omega}$, together with sample-level gate supervision $\mathcal{L}_{\mathrm{gate}}$, defined as
\begin{equation}
\mathcal{L}_{\mathrm{fusion}}=\mathcal{L}_{\mathrm{BCE}}+\mathcal{L}_{\mathrm{Dice}}+\lambda_{\mathrm{gate}}\mathcal{L}_{\mathrm{gate}},
\label{eq:fusion_loss}
\end{equation}
where $\lambda_{\mathrm{gate}}=0.20$ weights the auxiliary gate loss. Let $\Delta$ be the intersection-over-union (IoU) difference between the best thresholded local candidate and $P_0^{\Omega}$ against the thresholded target mask $Y^{\Omega}$ (at $0.5$) on the training ROI grid. Introducing a small dead-zone tolerance $\tau_{\mathrm{IoU}}=0.002$ (0.2\% IoU) to filter boundary discretization jitter on near-tied samples and prevent noisy binary gate targets, we define the gate target as
\begin{equation}
y_a=\begin{cases}0.5,&|\Delta|<\tau_{\mathrm{IoU}},\\1,&\Delta\geq\tau_{\mathrm{IoU}},\\0,&\Delta\leq-\tau_{\mathrm{IoU}},\end{cases}
\label{eq:fusion_gate_target}
\end{equation}
and $\mathcal{L}_{\mathrm{gate}}$ is the BCE between $a_s$ and $y_a$, encouraging local acceptance when crop hypotheses improve region overlap.

\subsection{Relation-Aware Signed Residual Correction}
\label{subsec:signed_correction}

Taking the frozen fusion anchor $P_A$ as a spatial reference, $\Phi_{\mathrm{corr}}$ models explicit relationships among the competing hypotheses to predict signed logit updates. Unlike the convex combination in~\eqref{eq:fusion_fusion}, a positive or negative logit residual can push $P_A(x)$ across the decision threshold even when all four input probabilities lie on the same incorrect side.

\emph{Relation-Aware Feature Representation.} Let $\mathcal{K}=\{g,l,d\}$. On the $192\times192$ ROI grid, we compute each candidate's anchor deviation, directional inter-candidate difference, and overall pairwise conflict as
\begin{equation}
\begin{aligned}
D_i^{\mathrm{anc}}(x)&=|C_i^{\Omega}(x)-P_A^{\Omega}(x)|,\quad i\in\mathcal{K},\\
D_i^{\mathrm{dir}}(x)&=\frac{1}{2}\sum_{j\in\mathcal{K},\,j\ne i}[C_i^{\Omega}(x)-C_j^{\Omega}(x)],\quad i\in\mathcal{K},\\
D^{\mathrm{abs}}(x)&=\frac{1}{9}\sum_{i,j\in\mathcal{K}}|C_i^{\Omega}(x)-C_j^{\Omega}(x)|,
\end{aligned}
\label{eq:frac_relation_maps}
\end{equation}
where $D^{\mathrm{abs}}$ averages pairwise absolute differences over all ordered pairs in $\mathcal{K}\times\mathcal{K}$. Here, $\{D_i^{\mathrm{anc}}\}$ quantifies discrepancies from the current anchor, $\{D_i^{\mathrm{dir}}\}$ preserves signed candidate tendencies toward foreground expansion or suppression, and $D^{\mathrm{abs}}$ summarizes mutual disagreement, jointly providing structured inductive biases for estimating residual sign, magnitude, and spatial support.

Concatenating these relation maps with aligned appearance, probability, edge, coordinate, and gate cues on the $192\times192$ grid forms a 19-channel input given by
\begin{equation}
\begin{aligned}
X_R=\operatorname{Concat}\bigl(&I^{\Omega},P_0^{\Omega},P_A^{\Omega},\{C_i^{\Omega}\},\{D_i^{\mathrm{anc}}\},E_A,\\
&\{D_i^{\mathrm{dir}}\},D^{\mathrm{abs}},X_c,Y_c,a_s\bigr),
\end{aligned}
\label{eq:frac_relation_input}
\end{equation}
where $E_A=|P_A^{\Omega}-\operatorname{AvgPool}_{3\times3}(P_A^{\Omega})|$ highlights soft anchor boundaries and $a_s$ is spatially broadcast. A convolutional encoder maps $X_R$ to half-resolution features $F_{\mathrm{enc}}$, which are modulated by $[t_g;t_l]$ through learned channel-wise FiLM parameters $(\gamma,\beta)$ as $(1+\gamma)\odot F_{\mathrm{enc}}+\beta$, where $\odot$ denotes channel-wise multiplication. A further convolutional block produces low-resolution features $F_L$, and skip-connected upsampling recovers full-grid relation-aware features $F_R$.

\emph{Gated Signed Residual Prediction.} To decouple update polarity from modulation strength, $\Phi_{\mathrm{corr}}$ predicts a signed response $z$ and a nonnegative gate $s$ from $F_R$ as
\begin{equation}
\begin{aligned}
z(x)&=\tanh(h_z(F_R)(x)),\\
b(x)&=\tfrac12+\tfrac12\sigma(h_e(F_R)(x)),\\
s(x)&=\sigma(h_s(F_R)(x))\,q_s\,b(x)\,\tanh([\kappa]_+),
\end{aligned}
\label{eq:frac_signed_gate}
\end{equation}
where $h_z$, $h_s$, and $h_e$ are pixel-wise convolutional heads, $q_s\in[0,1]$ is a sample-level sigmoid predicted from globally pooled $F_L$ through a two-layer MLP, and $\kappa$ is a learnable scalar gain constrained to be nonnegative via $[\kappa]_+=\max(\kappa,0)$. The boundary factor $b(x)\in[0.5,1]$ permits stronger refinement near predicted edges without restricting interior recovery. Because $s(x)\geq0$, $z(x)\in[-1,1]$ alone governs the correction sign.

Upsampling $s$ and $z$ to the native ROI resolution through $\mathcal{U}(\cdot)$, we compute the scaled logit residual $\delta_R(x)$ and updated candidate probability $\tilde{P}(x)$ within $\Omega$ as
\begin{equation}
\begin{aligned}
\delta_R(x)&=\alpha\,\mathcal{U}(s)(x)\,\mathcal{U}(z)(x),\\
\tilde{P}(x)&=\sigma\bigl(\operatorname{logit}(\operatorname{clip}_{10^{-5}}(P_A(x)))+\delta_R(x)\bigr),\\
P(x)&=\begin{cases}
P_A(x),&\delta_R(x)=0,\\
\tilde{P}(x),&\delta_R(x)\ne0,
\end{cases}
\quad x\in\Omega,
\end{aligned}
\label{eq:frac_signed_update}
\end{equation}
where $\alpha=2.5$ is the residual scaling factor, $\operatorname{logit}(p)=\ln\frac{p}{1-p}$ is the natural log-odds transform, and $\operatorname{clip}_{\varepsilon}(\cdot)$ bounds probabilities to $[\varepsilon,1-\varepsilon]$. Positive and negative $\delta_R(x)$ enable controlled foreground recovery and FP suppression beyond the convex candidate range within $\Omega$. In practice, the zero-residual branch is implemented with a straight-through estimator~\cite{bengio2013ste} $\tilde{P}(x)+\operatorname{sg}[P_A(x)-\tilde{P}(x)]$ (where $\operatorname{sg}[\cdot]$ stops gradients), so initializing $h_z$ to zero and $\kappa$ to $0.05$ preserves $P_A$ exactly in the forward pass while maintaining end-to-end gradient flow.

\emph{Correction Objective.} With all upstream modules frozen, $\Phi_{\mathrm{corr}}$ is trained with full-image region overlap, pixel-level BCE, anchor protection, and boundary supervision, expressed as
\begin{equation}
\begin{aligned}
\mathcal{L}_{\mathrm{corr}}={}&1-J(P,Y)+\lambda_{\mathrm{BCE}}\mathcal{L}_{\mathrm{BCE}}\\
&+\lambda_{\mathrm{protect}}\mathcal{L}_{\mathrm{protect}}+\lambda_{\mathrm{edge}}\mathcal{L}_{\mathrm{edge}},
\end{aligned}
\label{eq:frac_corr_loss}
\end{equation}
where $(\lambda_{\mathrm{BCE}},\lambda_{\mathrm{protect}},\lambda_{\mathrm{edge}})=(0.20,0.15,0.025)$ weight the auxiliary pixel-level, anchor-protection, and boundary terms. Let $S_{\cap}^{\mathrm{out}}$ and $S_{\cup}^{\mathrm{out}}$ denote the hard foreground intersection and union between the binarized global prediction $\mathbb{I}[P_0\geq0.5]$ and ground-truth mask $Y$ outside $\Omega$, and let $p=\operatorname{clip}_{10^{-6}}(P)$. Accounting for outside-ROI regions defines the differentiable full-image soft IoU $J(P,Y)$, which aligns local optimization directly with full-image overlap. Specifically, $J(P,Y)$ is computed as
\begin{equation}
\begin{aligned}
S_{\cap}&=S_{\cap}^{\mathrm{out}}+\sum_{x\in\Omega}p(x)Y(x),\\
S_{\cup}&=S_{\cup}^{\mathrm{out}}+\sum_{x\in\Omega}[p(x)+Y(x)-p(x)Y(x)],\\
J(P,Y)&=S_{\cap}/\max(S_{\cup},1).
\end{aligned}
\label{eq:frac_soft_iou}
\end{equation}
Here, $\mathcal{L}_{\mathrm{BCE}}$ is evaluated on native-resolution pixels in $\Omega$ using logits of probabilities clipped to $[10^{-5},1-10^{-5}]$. Defining $M(x)=\mathbb{I}[\mathbb{I}[P_A(x)\geq0.5]=Y(x)]$ to indicate pixels already correctly classified by the anchor, the protection loss preserves confident anchor predictions while focusing updates on ambiguous regions, written as
\begin{equation}
\mathcal{L}_{\mathrm{protect}}=\frac{\sum_{x\in\Omega}M(x)|p(x)-P_A(x)|}{\max(\sum_{x\in\Omega}M(x),1)}.
\label{eq:frac_protect}
\end{equation}
Finally, $\mathcal{L}_{\mathrm{edge}}$ is the logit-level BCE between $h_e(F_R)$ and the soft boundary target $|Y^{\Omega}-\operatorname{AvgPool}_{3\times3}(Y^{\Omega})|$ on the $192\times192$ grid, jointly promoting region overlap, anchor stability, and sharp boundary delineation.

\begin{table*}[!t]
\caption{Comparison on the DRSeg test set (\%). Best and second-best results are in bold and underlined, respectively. Here, * denotes the mean of the three equal-sized reasoning subsets, and -- denotes unreported results.}
\label{tab:drseg_sota}
\centering

\footnotesize
\setlength{\tabcolsep}{2pt}
\renewcommand{\arraystretch}{1.10}
\begin{tabular*}{0.95\textwidth}{@{\extracolsep{\fill}}lclcccccccc@{}}
\toprule
\multicolumn{3}{c}{} & \multicolumn{2}{c}{All} &
\multicolumn{2}{c}{Attribute} & \multicolumn{2}{c}{Scene} &
\multicolumn{2}{c}{Spatial} \\
\cmidrule(lr){4-5}\cmidrule(lr){6-7}\cmidrule(lr){8-9}\cmidrule(lr){10-11}
Method & Year & Setting & gIoU & cIoU & gIoU & cIoU & gIoU & cIoU & gIoU & cIoU \\
\midrule
SegEarth-R1~\cite{li2025segearth} & 2025 & Zero-shot & 24.25\rlap{\textsuperscript{*}} & -- & 20.58 & 11.18 & 26.33 & 16.11 & 25.83 & 14.87 \\
LISA-13B-v1~\cite{lai2024lisa} & 2024 & Zero-shot & 47.53\rlap{\textsuperscript{*}} & -- & 52.65 & 48.12 & 47.08 & 42.41 & 42.85 & 37.94 \\
LISA-7B-v1~\cite{lai2024lisa} & 2024 & Zero-shot & 45.59\rlap{\textsuperscript{*}} & -- & 49.21 & 45.15 & 45.55 & 41.59 & 42.00 & 37.50 \\
PixelLM-7B~\cite{ren2024pixellm} & 2024 & Zero-shot & 43.74\rlap{\textsuperscript{*}} & -- & 46.87 & 49.55 & 43.07 & 45.49 & 41.28 & 40.94 \\
SAMTok~\cite{zhou2026samtok} & 2026 & Zero-shot & 61.34 & 58.73 & 66.54 & 63.76 & 58.88 & 58.13 & 58.59 & 54.51 \\
Sa2VA-SAM3-4B~\cite{yuan2025sa2va} & 2026 & Zero-shot & 65.00 & 63.63 & 68.03 & 66.72 & 62.87 & 62.43 & 64.11 & 61.90 \\
\midrule
LISA-7B-v1~\cite{lai2024lisa} & 2024 & SFT & 57.00\rlap{\textsuperscript{*}} & -- & 59.22 & 59.66 & 54.45 & 53.25 & 57.33 & 58.02 \\
PixelLM-7B~\cite{ren2024pixellm} & 2024 & SFT & 56.32\rlap{\textsuperscript{*}} & -- & 58.39 & 57.35 & 55.19 & 54.29 & 55.38 & 54.47 \\
PixDLM~\cite{ke2026pixdlm} & 2026 & SFT & 62.35 & 63.23 & 62.80 & 62.84 & 61.75 & 64.03 & 62.51 & 62.80 \\
FIRM-4B~\cite{tang2026firm} & 2026 & SFT & 75.30\rlap{\textsuperscript{*}} & -- & 76.79 & 77.44 & 74.13 & 75.19 & 74.98 & \textbf{75.15} \\
SAMTok~\cite{zhou2026samtok} & 2026 & SFT & 73.90 & 70.88 & 74.90 & 72.81 & 72.70 & 69.62 & 74.09 & 70.39 \\
Sa2VA-SAM3-4B~\cite{yuan2025sa2va} & 2026 & SFT & \underline{77.72} & \underline{76.04} & \underline{79.13} & \underline{78.83} & \underline{76.54} & \underline{75.21} & \underline{77.49} & 74.22 \\
\midrule
\textbf{FRAC (Ours)} & 2026 & SFT & \textbf{79.82} & \textbf{76.88} & \textbf{81.34} & \textbf{79.67} & \textbf{78.57} & \textbf{76.24} & \textbf{79.53} & \underline{74.85} \\
\bottomrule
\end{tabular*}
\end{table*}

\begin{table*}[!t]
\caption{Comparison on the RIS-LAD test set (\%). Best and second-best results are in bold and underlined, respectively.}
\label{tab:rislad_sota}
\centering

\footnotesize
\setlength{\tabcolsep}{2pt}
\renewcommand{\arraystretch}{1.10}
\begin{tabular*}{0.95\textwidth}{@{\extracolsep{\fill}}lcccccccc@{}}
\toprule
Method & Year & P@0.5 & P@0.6 & P@0.7 & P@0.8 & P@0.9 & oIoU & mIoU \\
\midrule
\multicolumn{9}{l}{\emph{(a) Conventional referring segmentation methods}} \\
LAVT~\cite{yang2022lavt} & 2022 & 31.67 & 27.04 & 23.02 & 17.55 & 8.58 & 41.97 & 30.14 \\
ASDA~\cite{yue2024asda} & 2024 & 33.19 & 26.85 & 20.16 & 12.78 & 3.94 & 37.53 & 33.33 \\
VATEX~\cite{nguyen2025vatex} & 2025 & 16.07 & 11.87 & 8.47 & 4.67 & 1.63 & 24.27 & 18.53 \\
\midrule
\multicolumn{9}{l}{\emph{(b) Remote sensing RRSIS methods}} \\
LGCE~\cite{yuan2024rrsis} & 2024 & 26.38 & 21.82 & 17.55 & 13.32 & 7.06 & 40.75 & 26.17 \\
RMSIN~\cite{liu2024rmsin} & 2024 & 43.36 & 38.11 & 32.36 & 25.08 & 13.75 & 48.82 & 39.60 \\
FIANet~\cite{lei2025fianet} & 2025 & 40.21 & 35.22 & 29.93 & 23.71 & 13.21 & 43.39 & 37.44 \\
RSRefSeg~\cite{chen2025rsrefseg} & 2025 & 44.73 & 40.21 & 36.30 & 30.91 & 21.46 & 47.71 & 41.16 \\
CADFormer~\cite{liu2025cadformer} & 2025 & 42.20 & 36.99 & 31.92 & 23.60 & 12.63 & 46.47 & 39.32 \\
SAARN~\cite{ye2026rislad} & 2026 & 45.02 & 39.34 & 33.37 & 26.24 & 15.31 & 49.60 & 41.67 \\
\midrule
\multicolumn{9}{l}{\emph{(c) MLLM and foundation-model methods}} \\
DeCo-B~\cite{lu2026deco} & 2026 & 51.10 & 46.30 & 40.80 & 31.90 & 15.50 & 50.30 & 47.10 \\
DeCo-L~\cite{lu2026deco} & 2026 & 56.10 & 51.60 & 45.90 & 35.50 & 18.90 & 54.80 & 50.20 \\
ReSaP-8B~\cite{lv2026resap} & 2026 & 51.28 & 47.88 & 43.06 & 36.62 & 19.33 & 53.44 & 45.62 \\
SAMTok~\cite{zhou2026samtok} & 2026 & 57.47 & 54.22 & 50.27 & \underline{41.55} & 20.85 & 53.25 & 50.03 \\
DroneSegEdit~\cite{chen2026dronesegedit} & 2026 & 54.83 & 49.84 & 46.44 & 40.75 & \underline{29.13} & 54.01 & \underline{52.78} \\
Sa2VA-SAM3-4B~\cite{yuan2025sa2va} & 2026 & \underline{59.86} & \underline{55.88} & \underline{50.78} & 40.61 & 21.93 & \underline{57.91} & 52.55 \\
\midrule
\textbf{FRAC (Ours)} & 2026 & \textbf{60.69} & \textbf{56.97} & \textbf{53.24} & \textbf{45.53} & \textbf{32.65} & \textbf{58.41} & \textbf{55.04} \\
\bottomrule
\end{tabular*}
\end{table*}

\section{Experiments and Analyses}
\label{sec:experiments}
\subsection{Datasets and Evaluation Metrics}
\label{subsec:datasets_metrics}

We evaluate FRAC on two language-guided segmentation benchmarks for low-altitude aerial imagery: DRSeg~\cite{ke2026pixdlm} and RIS-LAD~\cite{ye2026rislad}. Covering reasoning-oriented queries and referring expressions under oblique drone viewpoints, the two benchmarks provide complementary testbeds for evaluating contextual disambiguation and fine-grained mask delineation.

\emph{DRSeg.}
DRSeg is a UAV reasoning segmentation benchmark comprising 10,000 high-resolution images paired with reasoning queries and instance masks across three reasoning types (attribute, scene, and spatial reasoning) and three flight altitudes (30, 60, and 100~m). The dataset is partitioned into 2,999 training, 2,000 validation, and 5,001 test samples. Overall, 58.08\% of all annotated instances occupy less than 2\% of the image area, and in the test split 57.57\% fall below 2\% (with 11.38\% below 0.5\%).

\emph{RIS-LAD.}
RIS-LAD is an RIS benchmark tailored to low-altitude drone imagery. It comprises 13,871 image--text--mask triplets spanning eight object categories (\emph{people}, \emph{car}, \emph{motor}, \emph{bicycle}, \emph{tricycle}, \emph{truck}, \emph{bus}, and \emph{boat}) in $1080\times1080$-pixel patches captured at altitudes of 30--100~m and oblique angles of $30^\circ\text{--}60^\circ$ across daytime and nighttime urban scenes. Following a 7:1:2 split, it contains 9,712 training, 1,396 validation, and 2,763 test samples. Over 90\% of all annotated instances occupy less than 10\% of the image area, and in the test split 93.96\% occupy less than 2\% (with 70.10\% below 0.5\%), which places stringent demands on small-target localization and boundary fidelity.

\emph{Evaluation Metrics.}
Following the respective benchmark protocols, we adopt generalized IoU (gIoU) and cumulative IoU (cIoU) for DRSeg, and mean IoU (mIoU) and overall IoU (oIoU) for RIS-LAD; the two pairs follow identical aggregation definitions, given by
\begin{equation}
\begin{aligned}
\mathrm{gIoU}=\mathrm{mIoU}
&=\frac{1}{N}\sum_{i=1}^{N}
\frac{|\hat{Y}_i\cap Y_i|}{|\hat{Y}_i\cup Y_i|},\\
\mathrm{cIoU}=\mathrm{oIoU}
&=\frac{\sum_{i=1}^{N}|\hat{Y}_i\cap Y_i|}
{\sum_{i=1}^{N}|\hat{Y}_i\cup Y_i|},
\end{aligned}
\label{eq:evaluation_iou}
\end{equation}
where $\hat{Y}_i$ and $Y_i$ denote the predicted and ground-truth foreground pixel sets of the $i$th test sample, and $N$ is the number of test samples. In low-altitude UAV scenes, small targets dominate the instance count (e.g., 70.10\% of RIS-LAD test targets occupy less than 0.5\% of the image area), whereas a few large objects contribute orders of magnitude more pixels. Because cIoU and oIoU weight samples by union area, they are heavily dominated by large-area targets and can mask improvements on small instances. By contrast, gIoU and mIoU weight every instance equally and thus directly reflect refinement gains on small aerial targets. All masks are evaluated at original image resolutions. We also report precision at IoU thresholds (P@$t$), measuring the percentage of test samples whose IoU exceeds $t$. We follow the standard seven-metric protocol with $t\in\{0.5,0.6,0.7,0.8,0.9\}$ on RIS-LAD and report P@0.5, P@0.7, and P@0.9 in the DRSeg ablations to assess high-overlap delineation.

\subsection{Implementation Details}
\label{subsec:implementation}

\emph{Network Configuration.}
We adopt the public Sa2VA-Qwen3-VL-4B-SAM3 checkpoint~\cite{yuan2025sa2va,bai2025qwen3vl,carion2026sam3}, denoted Sa2VA-SAM3-4B, and adapt it separately to each benchmark. Its Qwen3-VL-4B-Instruct backbone provides multimodal semantic grounding, while the PVS vision backbone and mask decoder of SAM~3 perform feature extraction and mask decoding. Within each benchmark, whole-image and crop-based inference share the same adapted backbone. For $\Phi_{\mathrm{roi}}$, the input image and $P_0$ are resized to $256\times256$ pixels, producing center and scale maps on a $128\times128$ grid with a minimum ROI side length of 160 pixels and a training context expansion factor of 2.0. Both $\Phi_{\mathrm{fusion}}$ and $\Phi_{\mathrm{corr}}$ operate on a $192\times192$ ROI grid conditioned on 256-dimensional semantic vectors. The residual correction head takes a 19-channel spatial input with a base channel width of 48, residual scaling factor $\alpha=2.5$, and initial gain $\kappa=0.05$, contributing 0.51M parameters on top of the 0.86M parameters of the ROI and fusion modules (1.37M added parameters in total).

\emph{Training Strategy.}
All models are implemented in PyTorch, and experiments are conducted on a single NVIDIA A100 GPU with a fixed random seed of 42. Following the official dataset partitions in Section~\ref{subsec:datasets_metrics} (2,999/2,000/5,001 on DRSeg and 9,712/1,396/2,763 on RIS-LAD for training/validation/test), every trainable stage is optimized exclusively on the training split, model selection and early stopping rely strictly on the validation split, and the test split remains completely isolated. For benchmark adaptation of Sa2VA-SAM3-4B, the Qwen3-VL LLM backbone and visual encoder are frozen, while LoRA~\cite{hu2022lora} ($r=128$, $\alpha_{\mathrm{LoRA}}=256$, dropout 0.05, together with \texttt{lm\_head} and \texttt{embed\_tokens}) and the SAM~3 mask decoder are fine-tuned in BF16 precision for 10 epochs using AdamW~\cite{loshchilov2019adamw} (learning rate $4\times10^{-5}$, weight decay 0.05, effective batch size 8, 5\% warmup ratio, and BCE/Dice mask loss weights of 2.0/0.5).

With the adapted Sa2VA-SAM3-4B backbone completely frozen, FRAC is trained sequentially across stages using identical loss weights and hyperparameters on both benchmarks. First, $\Phi_{\mathrm{roi}}$ and $\Phi_{\mathrm{fusion}}$ are trained sequentially (with $\Phi_{\mathrm{roi}}$ additionally frozen during fusion training) for 12 and 10 epochs without early stopping, using AdamW (weight decay 0.01, batch size 8, gradient accumulation 2, gradient norm clip 1.0), base learning rates of $3\times10^{-4}$ and $2\times10^{-4}$, a 5\% linear warmup, and cosine decay to 5\% of the base rate. Checkpoints are selected on the validation split using the ROI compactness--coverage score and validation gIoU/mIoU, respectively. Subsequently, with all upstream modules ($\Phi_{\mathrm{global}}$, $\Phi_{\mathrm{hyp}}$, $\Phi_{\mathrm{roi}}$, and $\Phi_{\mathrm{fusion}}$) frozen, $\Phi_{\mathrm{corr}}$ is trained alone under~\eqref{eq:frac_corr_loss} using AdamW (learning rate $1\times10^{-4}$, weight decay 0.01, batch size 1, gradient norm clip 5.0) for up to 30 epochs with early-stopping patience 8 monitored on validation instance-level IoU (gIoU/mIoU).

\emph{Evaluation Protocol.}
Across all experiments, checkpoints and configurations are selected on the validation split, and the test split is reserved strictly for final evaluation. Within each benchmark, stage-wise comparisons share identical backbone and upstream modules on the same test samples, with local refinement applied inside $\Omega$ and final masks binarized at 0.5.

\subsection{Comparison with Existing Methods}
\label{subsec:sota_comparison}

We compare FRAC against conventional referring segmentation models, remote-sensing-specific architectures, and foundation-model-based methods under zero-shot and supervised fine-tuning (SFT) protocols. Published results are taken from PixDLM~\cite{ke2026pixdlm} and FIRM~\cite{tang2026firm} on DRSeg, and from SAARN~\cite{ye2026rislad}, DeCo~\cite{lu2026deco}, ReSaP~\cite{lv2026resap}, and DroneSegEdit~\cite{chen2026dronesegedit} on RIS-LAD. In addition, SAMTok~\cite{zhou2026samtok} and Sa2VA-SAM3-4B are evaluated under matched adaptation protocols on both benchmarks, with whole-image inference of the adapted Sa2VA-SAM3-4B serving as our matched global baseline.

\subsubsection{Quantitative Results on DRSeg}
As reported in Table~\ref{tab:drseg_sota}, FRAC achieves state-of-the-art performance on DRSeg with 79.82\% overall gIoU and 76.88\% cIoU. Compared with the recent 4B reasoning model FIRM-4B, FRAC improves gIoU by 4.55\%, 4.44\%, and 4.55\% across attribute, scene, and spatial reasoning while maintaining comparable spatial cIoU (74.85\% vs.\ 75.15\%).

Relative to the matched global baseline under the identical adapted backbone, FRAC improves overall gIoU by 2.10\% and cIoU by 0.84\%, delivering consistent gIoU gains exceeding 2.0\% across every reasoning type (+2.21\%, +2.03\%, and +2.04\%). Consistent with the equal-instance weighting of gIoU, this larger gain confirms FRAC's strength in recovering small, reasoning-intensive aerial targets.

\subsubsection{Quantitative Results on RIS-LAD}
As shown in Table~\ref{tab:rislad_sota}, FRAC achieves state-of-the-art performance on RIS-LAD, sweeping all seven metrics with 55.04\% mIoU, 58.41\% oIoU, and 32.65\% P@0.9. It surpasses the benchmark baseline SAARN by 13.37\% in mIoU and 17.34\% in P@0.9, outperforms the larger ReSaP-8B by 9.42\% in mIoU, and improves over the strongest prior method DroneSegEdit by 2.26\% in mIoU and 3.52\% in P@0.9.

Over the matched global baseline, FRAC elevates mIoU by 2.49\% and oIoU by 0.50\%, with precision gains expanding monotonically from +0.83\% at P@0.5 to +10.72\% at P@0.9. Breaking down this two-stage progression beyond the end-to-end comparison in Table~\ref{tab:rislad_sota}, Stage-1 adaptive fusion alone reaches 53.47\% mIoU, 58.63\% oIoU, and 25.52\% P@0.9; Stage-2 relation-aware signed residual correction then adds a further +1.57\% in mIoU and +7.13\% in P@0.9 while preserving comparable oIoU ($-0.22\%$). Overall, the strong mIoU and P@0.9 gains together with stable oIoU show that FRAC substantially sharpens fine-grained drone target masks across both benchmarks.

\begin{table}[!t]
\caption{Category-wise mIoU comparison on the RIS-LAD test set (\%). Best results in each row are highlighted in bold.}
\label{tab:rislad_categories}
\centering
\footnotesize
\setlength{\tabcolsep}{2pt}
\renewcommand{\arraystretch}{1.10}
\begin{tabular*}{0.98\columnwidth}{@{\extracolsep{\fill}}lccc@{}}
\toprule
Category & SAMTok & Sa2VA-SAM3-4B & FRAC (Ours) \\
\midrule
People & 38.50 & 41.21 & \textbf{43.72} \\
Bus & 67.97 & 67.21 & \textbf{69.37} \\
Truck & 57.91 & 62.04 & \textbf{64.49} \\
Car & 57.72 & 62.80 & \textbf{65.51} \\
Motor & 42.88 & 43.50 & \textbf{45.87} \\
Tricycle & \textbf{62.29} & 58.25 & 61.37 \\
Bicycle & 38.73 & 39.91 & \textbf{42.13} \\
Boat & \textbf{29.31} & 24.23 & 25.05 \\
\midrule
All & 50.03 & 52.55 & \textbf{55.04} \\
\bottomrule
\end{tabular*}
\end{table}

In Table~\ref{tab:rislad_categories}, we further break down RIS-LAD test mIoU across all eight object categories against SAMTok and the matched global baseline Sa2VA-SAM3-4B. Relative to Sa2VA-SAM3-4B, FRAC improves mIoU consistently across every category (+0.82\% to +3.12\%), with pronounced gains on compact, densely distributed targets such as \emph{tricycle} (+3.12\%), \emph{car} (+2.71\%), \emph{people} (+2.51\%), \emph{truck} (+2.45\%), and \emph{motor} (+2.37\%). FRAC also surpasses SAMTok in mIoU on six of the eight categories, which account for 94.10\% of the test samples. On the two remaining minority classes (\emph{tricycle} and \emph{boat}), the Sa2VA-SAM3-4B baseline starts lower than SAMTok, yet FRAC still lifts both categories above the baseline (+3.12\% and +0.82\% in mIoU).

\begin{figure*}[!t]
  \centering
  \includegraphics[width=\textwidth]{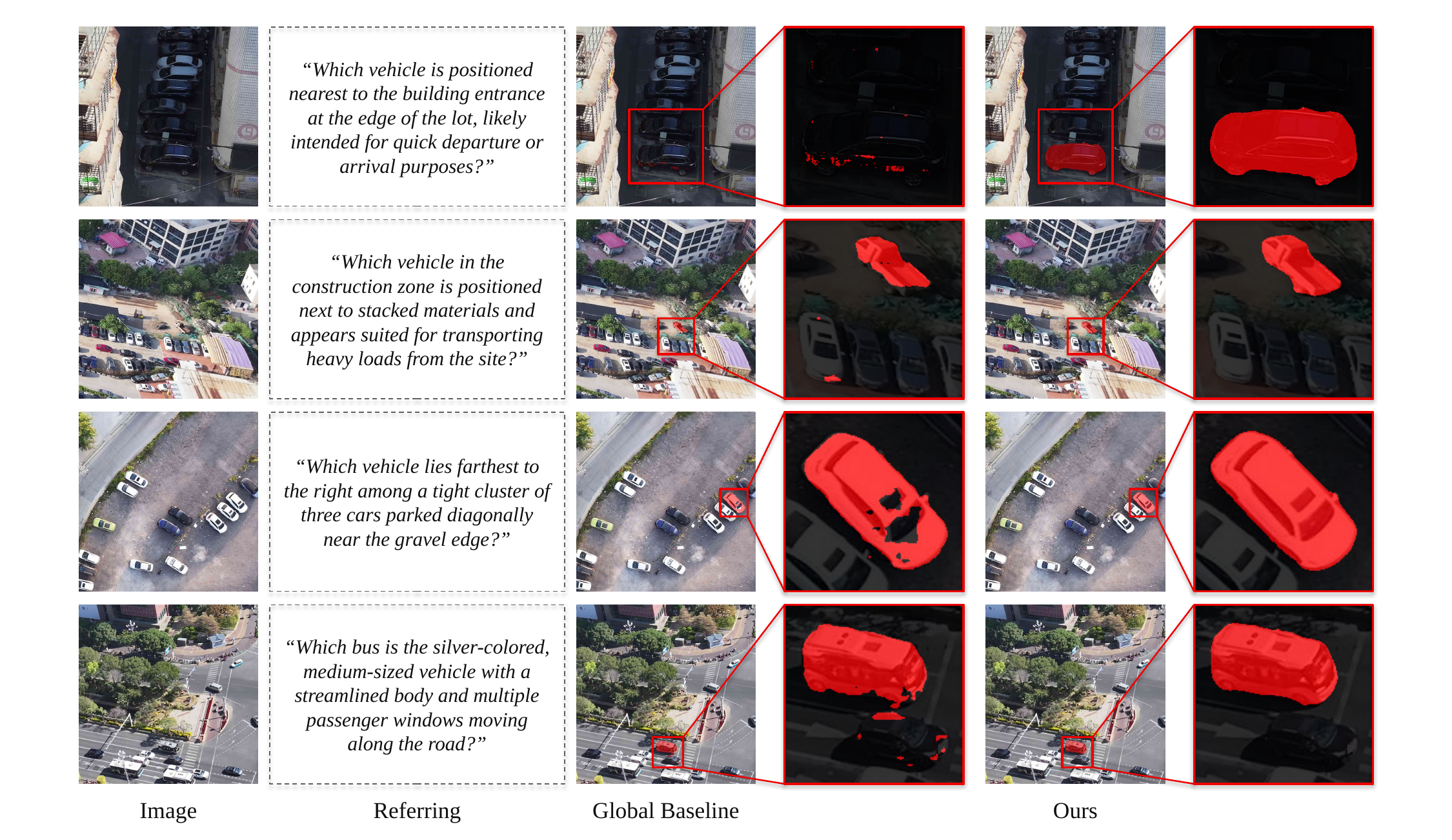}
  \caption{Qualitative comparisons between the matched global baseline and FRAC (Ours) on DRSeg. Each row shows the input image, referring query, and predicted masks, with red overlays denoting predicted foreground and red boxes marking enlarged regions.}
  \label{fig:qualitative_comparisons}
\end{figure*}

\begin{figure*}[!t]
  \centering
  \includegraphics[width=\textwidth]{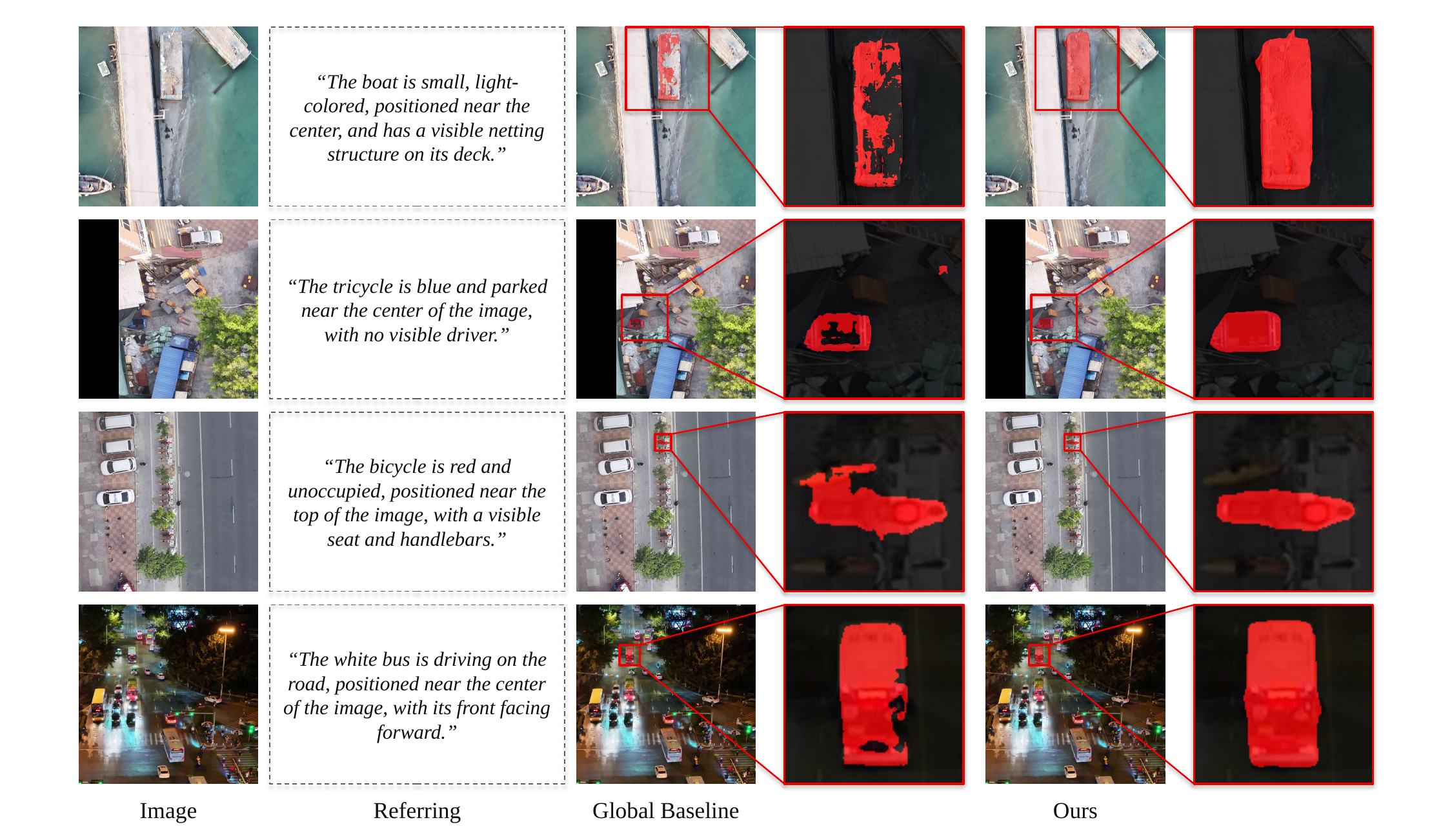}
  \caption{Qualitative comparisons between the matched global baseline and FRAC (Ours) on RIS-LAD. Each row shows the input image, referring query, and predicted masks, with red overlays denoting predicted foreground and red boxes marking enlarged regions.}
  \label{fig:qualitative_rislad}
\end{figure*}

\subsubsection{Qualitative Comparisons}
\label{subsubsec:qualitative_comparisons}
In Fig.~\ref{fig:qualitative_comparisons}, we compare FRAC against the matched global baseline on representative DRSeg scenes spanning spatial relations, functional cues, and object attributes. In the first row, whole-image inference captures only fragmented pixels of a vehicle in a shadowed parking lane, whereas FRAC recovers a complete silhouette. In the second row, FRAC delineates the construction vehicle cleanly while suppressing false activations on a nearby car. In the third row, it fills interior omissions within the target vehicle among tightly parked diagonal cars, and in the last row it suppresses adjacent-car distractors while sharpening the bus contour.

In Fig.~\ref{fig:qualitative_rislad}, we further illustrate qualitative comparisons on RIS-LAD across compact and oblique low-altitude targets. In the first row, FRAC recovers the complete hull contour of the small light-colored boat where whole-image inference omits part of the structure. In the second and third rows, FRAC sharpens the contours of the compact blue tricycle and the tiny red bicycle near the upper image border, suppressing boundary spill and filling missed fine structures. In the fourth row, it produces a cleaner, more complete silhouette of the white bus along the roadway. Together with Fig.~\ref{fig:qualitative_comparisons}, these visual gains in foreground completeness and distractor suppression corroborate the quantitative improvements above, and the roles of both refinement stages are analyzed further in Sections~\ref{subsec:ablation} and~\ref{subsec:further_analysis}.

\subsection{Ablation Study}
\label{subsec:ablation}

To evaluate the key designs of FRAC, we conduct systematic ablations on the DRSeg test set covering spatially adaptive evidence fusion, two-stage refinement, relation-aware representation, signed residual correction, the correction objective, and sensitivity to key hyperparameters. All variants share the identical adapted backbone and candidate generation process, while for the correction ablations we fix the spatial encoder architecture and vary only the target design factor.

\begin{table}[!t]
\caption{Ablation of evidence fusion on DRSeg (\%). Best results are highlighted in bold.}
\label{tab:fusion_ablation}
\centering

\footnotesize
\setlength{\tabcolsep}{2pt}
\renewcommand{\arraystretch}{1.10}
\begin{tabular*}{0.98\columnwidth}{@{\extracolsep{\fill}}lccccc@{}}
\toprule
Method & gIoU & cIoU & P@0.5 & P@0.7 & P@0.9 \\
\midrule
\multicolumn{6}{l}{\emph{(a) Individual candidate predictions}} \\
Global Baseline & 77.72 & 76.04 & 85.12 & 79.12 & 56.21 \\
Global-SEG & 60.18 & 68.69 & 65.43 & 48.89 & 28.07 \\
Local-SEG & 75.62 & 74.53 & 81.50 & 75.62 & 56.77 \\
Dual-SEG & 76.69 & 75.43 & 83.02 & 76.22 & 56.75 \\
\midrule
\multicolumn{6}{l}{\emph{(b) Evidence fusion strategies}} \\
Uniform Fusion & 76.51 & 75.84 & 82.78 & 76.56 & 57.03 \\
Adaptive Weighting Only & 77.73 & 76.16 & 83.86 & 77.78 & 59.21 \\
Acceptance Gating Only & 78.68 & 76.48 & \textbf{85.24} & \textbf{79.30} & 60.23 \\
Adaptive Fusion & \textbf{78.93} & \textbf{76.58} & 85.16 & 79.28 & \textbf{61.03} \\
\bottomrule
\end{tabular*}
\end{table}

\subsubsection{Effectiveness of Evidence Fusion}
As shown in Table~\ref{tab:fusion_ablation}(a), Dual-SEG outperforms Local-SEG by 1.07\% in gIoU (76.69\% vs.\ 75.62\%) and substantially exceeds Global-SEG, validating the unit-direction semantic synthesis in~\eqref{eq:dual_seg}. Moreover, both Local-SEG and Dual-SEG surpass the global baseline in P@0.9 (56.77\% and 56.75\% vs.\ 56.21\%) while trailing in overall gIoU, showing that native-resolution crops sharpen fine target boundaries whereas unselective ROI replacement introduces contextual drift. As shown in Table~\ref{tab:fusion_ablation}(b), uniformly averaging all four probability maps within $\Omega$ likewise lowers gIoU to 76.51\%. In contrast, adaptive fusion reaches 78.93\% gIoU, 76.58\% cIoU, and 61.03\% P@0.9, surpassing the global baseline by 1.21\%, 0.54\%, and 4.82\%, respectively. Fixing the acceptance gate to $a(x)=0.75$ in~\eqref{eq:fusion_fusion} (Adaptive Weighting Only) or setting uniform candidate weights $\pi_i=1/3$ (Acceptance Gating Only) yields 77.73\% and 78.68\% gIoU, showing that acceptance gating prevents unreliable local crops from degrading global predictions, while adaptive candidate weighting further boosts P@0.9 from 60.23\% to 61.03\% by emphasizing the most accurate local hypothesis along fine contours.

\begin{table}[!t]
\caption{Ablation of two-stage refinement on DRSeg (\%). Best results are highlighted in bold.}
\label{tab:stage_ablation}
\centering

\footnotesize
\setlength{\tabcolsep}{2pt}
\renewcommand{\arraystretch}{1.10}
\begin{tabular*}{0.98\columnwidth}{@{\extracolsep{\fill}}lccccc@{}}
\toprule
Method & gIoU & cIoU & P@0.5 & P@0.7 & P@0.9 \\
\midrule
Global Baseline & 77.72 & 76.04 & 85.12 & 79.12 & 56.21 \\
Adaptive Fusion & 78.93 & 76.58 & 85.16 & 79.28 & 61.03 \\
Global-Anchor Correction & 79.20 & 76.59 & 85.18 & 79.46 & 61.57 \\
FRAC & \textbf{79.82} & \textbf{76.88} & \textbf{85.32} & \textbf{79.54} & \textbf{63.47} \\
\bottomrule
\end{tabular*}
\end{table}

\subsubsection{Effectiveness of Two-Stage Refinement}
In Table~\ref{tab:stage_ablation}, we evaluate the benefit of decoupling evidence fusion from residual correction by comparing FRAC against Global-Anchor Correction, which constructs anchor-dependent features and logit updates directly around $P_0$ using the same candidate hypotheses. Refining $P_0$ directly attains 79.20\% gIoU and 61.57\% P@0.9, whereas refining the fusion anchor $P_A$ further elevates gIoU by 0.62\%, cIoU by 0.29\%, and P@0.9 by 1.90\%. By first reconciling cross-view discrepancies within the probability convex hull, adaptive fusion supplies a cleaner spatial reference $P_A$ and more informative anchor deviations $\{D_i^{\mathrm{anc}}\}$, enabling $\Phi_{\mathrm{corr}}$ to focus capacity on shared-error revision and fine boundary alignment. Overall, FRAC improves P@0.5, P@0.7, and P@0.9 by 0.20\%, 0.42\%, and 7.26\% over the global baseline, demonstrating pronounced gains in high-overlap mask delineation.

\begin{table}[!t]
\caption{Ablation of relation-aware representation on DRSeg (\%). Cand., Dev., and Conf.\ denote raw candidate maps, anchor deviations, and inter-candidate conflicts, respectively. Best results are highlighted in bold.}
\label{tab:relations}
\centering

\footnotesize
\setlength{\tabcolsep}{2pt}
\renewcommand{\arraystretch}{1.10}
\begin{tabular*}{0.98\columnwidth}{@{\extracolsep{\fill}}cccccccc@{}}
\toprule
Cand. & Dev. & Conf. & gIoU & cIoU & P@0.5 & P@0.7 & P@0.9 \\
\midrule
$\times$ & $\times$ & $\times$ & 79.33 & 76.71 & 85.24 & 79.46 & 61.91 \\
$\checkmark$ & $\times$ & $\times$ & 79.56 & 76.85 & \textbf{85.34} & \textbf{79.62} & 62.51 \\
$\times$ & $\checkmark$ & $\checkmark$ & 79.58 & 76.53 & 85.02 & 79.38 & 62.71 \\
$\checkmark$ & $\times$ & $\checkmark$ & 79.62 & 76.65 & 85.20 & 79.50 & 62.75 \\
$\checkmark$ & $\checkmark$ & $\times$ & 79.68 & 76.72 & 85.24 & 79.54 & 63.01 \\
$\checkmark$ & $\checkmark$ & $\checkmark$ & \textbf{79.82} & \textbf{76.88} & 85.32 & 79.54 & \textbf{63.47} \\
\bottomrule
\end{tabular*}
\end{table}

\subsubsection{Effectiveness of Relation-Aware Representation}
In Table~\ref{tab:relations}, Cand., Dev., and Conf.\ denote raw candidate maps $\{C_i^{\Omega}\}$, anchor deviations $\{D_i^{\mathrm{anc}}\}$, and directional and absolute inter-candidate conflicts $\{D_i^{\mathrm{dir}},D^{\mathrm{abs}}\}$ in~\eqref{eq:frac_relation_maps}--\eqref{eq:frac_relation_input}, respectively. The $(\times,\times,\times)$ baseline retains the remaining nine channels $(I^{\Omega},P_0^{\Omega},P_A^{\Omega},E_A,X_c,Y_c,a_s)$ with disabled feature groups zero-masked so that the fusion anchor and parameter count (0.51M) remain identical across all variants.

Every partial combination improves gIoU and P@0.9 over the $(\times,\times,\times)$ baseline (79.33\% gIoU and 61.91\% P@0.9), and adding raw candidate probabilities Cand.\ alone ($(\checkmark,\times,\times)$) raises gIoU by 0.23\% and P@0.9 by 0.60\% while attaining slightly higher P@0.5 (85.34\%) and P@0.7 (79.62\%). Further incorporating explicit relation maps Dev.\ and Conf.\ ($(\checkmark,\checkmark,\checkmark)$) delivers an additional 0.26\% gain in gIoU and 0.96\% gain in P@0.9, achieving the best gIoU (79.82\%), cIoU (76.88\%), and P@0.9 (63.47\%) overall. Removing Cand., Dev., or Conf.\ individually from the full model reduces gIoU by 0.24\%, 0.20\%, and 0.14\% and P@0.9 by 0.76\%, 0.72\%, and 0.46\%, respectively. While Cand.\ provides raw hypothesis probabilities, Dev.\ measures candidate discrepancies from the fusion anchor and Conf.\ captures signed and absolute mutual disagreements, jointly equipping $\Phi_{\mathrm{corr}}$ with structured cues for high-overlap residual estimation.

\begin{table}[!t]
\caption{Ablation of residual correction on DRSeg (\%). Best results are highlighted in bold.}
\label{tab:mechanism}
\centering

\footnotesize
\setlength{\tabcolsep}{2pt}
\renewcommand{\arraystretch}{1.10}
\begin{tabular*}{0.98\columnwidth}{@{\extracolsep{\fill}}lccccc@{}}
\toprule
Configuration & gIoU & cIoU & P@0.5 & P@0.7 & P@0.9 \\
\midrule
\multicolumn{6}{l}{\emph{(a) Correction formulation}} \\
Direct Mask Prediction & 79.72 & 76.61 & 85.12 & 79.34 & 63.09 \\
Probability-Space Residual & 79.72 & 76.62 & 85.28 & 79.28 & 63.47 \\
\midrule
\multicolumn{6}{l}{\emph{(b) Residual modulation}} \\
w/o Pixel Gate & 79.70 & 76.21 & 85.26 & 79.48 & 63.05 \\
w/o Sample Gate & \textbf{79.82} & 76.71 & 85.32 & 79.52 & 63.43 \\
w/o Boundary Modulation & 79.81 & 76.71 & 85.34 & 79.56 & \textbf{63.59} \\
\midrule
\multicolumn{6}{l}{\emph{(c) Loss components}} \\
w/o BCE & 79.80 & 76.60 & 85.28 & 79.46 & 63.35 \\
w/o Protection Loss & 79.75 & 76.81 & \textbf{85.42} & 79.58 & 63.03 \\
w/o Edge Loss & 79.79 & 76.76 & 85.26 & \textbf{79.60} & 63.45 \\
\midrule
FRAC & \textbf{79.82} & \textbf{76.88} & 85.32 & 79.54 & 63.47 \\
\bottomrule
\end{tabular*}
\end{table}

\subsubsection{Effectiveness of Signed Residual Correction}
In Table~\ref{tab:mechanism}(a), we compare logit-space residual reconstruction in~\eqref{eq:frac_signed_update} with Direct Mask Prediction (which predicts ROI mask logits directly without residual anchoring or gating) and Probability-Space Residual (which adds $\delta_R$ directly to $P_A$ with $[0,1]$ clamping). Logit-space residual correction improves gIoU by 0.10\% and cIoU by 0.27\% and 0.26\% over these two alternatives, as updating anchored logits naturally respects probability saturation near confident regions without hard clamping.

In Table~\ref{tab:mechanism}(b), we ablate the modulation terms in~\eqref{eq:frac_signed_gate} by setting $\sigma(h_s)=1$ (w/o Pixel Gate), $q_s=1$ (w/o Sample Gate), or $b(x)=1$ while retaining the auxiliary edge head (w/o Boundary Modulation). Removing the pixel-level gate causes the sharpest cIoU drop ($-0.67\%$, from 76.88\% to 76.21\%) together with a 0.42\% drop in P@0.9, demonstrating that spatial selectivity is essential to prevent unconstrained updates across large background or interior regions. Sample-level gating and boundary modulation each contribute a further 0.17\% in cIoU while preserving gIoU, indicating that multi-level modulation balances instance-level accuracy with cumulative pixel overlap.

\subsubsection{Effect of Loss Components}
In Table~\ref{tab:mechanism}(c), we remove each auxiliary term from~\eqref{eq:frac_corr_loss} while retaining the complete correction architecture (including $b(x)$ when $\mathcal{L}_{\mathrm{edge}}$ is disabled). Removing $\mathcal{L}_{\mathrm{BCE}}$ produces the largest cIoU decrease ($-0.28\%$), showing that dense pixel-level supervision complements region-level IoU optimization. Removing $\mathcal{L}_{\mathrm{protect}}$ incurs the largest drops in gIoU ($-0.07\%$) and P@0.9 ($-0.44\%$), confirming that penalizing deviations on already accurate anchor pixels preserves high-overlap masks, while removing $\mathcal{L}_{\mathrm{edge}}$ lowers cIoU by 0.12\%. Combining all four terms achieves the best joint gIoU and cIoU.

\begin{table}[!t]
\caption{Hyperparameter sensitivity of the residual correction stage on DRSeg (\%).}
\label{tab:hyperparam_sensitivity}
\centering

\footnotesize
\setlength{\tabcolsep}{2pt}
\renewcommand{\arraystretch}{1.10}
\begin{tabular*}{0.98\columnwidth}{@{\extracolsep{\fill}}lccccc@{}}
\toprule
Setting & gIoU & cIoU & P@0.5 & P@0.7 & P@0.9 \\
\midrule
\multicolumn{6}{l}{\emph{(a) Residual scaling factor $\alpha$ in~\eqref{eq:frac_signed_update}}} \\
$\alpha = 1.25$ & 79.63 & 76.85 & 85.36 & 79.54 & 63.09 \\
$\alpha = 2.5$ & 79.82 & 76.88 & 85.32 & 79.54 & 63.47 \\
$\alpha = 5.0$ & 79.82 & 76.71 & 85.28 & 79.52 & 63.51 \\
\midrule
\multicolumn{6}{l}{\emph{(b) Correction ROI grid resolution}} \\
$128 \times 128$ & 79.81 & 76.99 & 85.52 & 79.88 & 63.39 \\
$192 \times 192$ & 79.82 & 76.88 & 85.32 & 79.54 & 63.47 \\
$256 \times 256$ & 79.77 & 76.70 & 85.28 & 79.50 & 63.29 \\
\bottomrule
\end{tabular*}
\end{table}

\subsubsection{Sensitivity to Key Hyperparameters}
In Table~\ref{tab:hyperparam_sensitivity}, we evaluate the sensitivity of Stage-2 residual correction to two key hyperparameters while keeping all upstream modules and remaining settings fixed. For the residual scaling factor $\alpha$ in~\eqref{eq:frac_signed_update}, reducing $\alpha$ from our default 2.5 to 1.25 limits the maximum logit displacement available to overturn erroneous consensus in $P_A$, lowering gIoU by 0.19\% (to 79.63\%) and P@0.9 by 0.38\% (to 63.09\%). Increasing $\alpha$ to 5.0 maintains the same gIoU (79.82\%) and increases P@0.9 slightly by 0.04\%, but reduces cIoU by 0.17\% (to 76.71\%) due to overly aggressive logit updates on larger regions. We therefore adopt $\alpha=2.5$ to balance instance-level recovery with area-weighted overlap.

For the spatial ROI grid resolution of $\Phi_{\mathrm{corr}}$, gIoU varies by only 0.05\% across $\{128,192,256\}$ (79.77\%--79.82\%). A coarser $128\times128$ grid slightly favors lower-threshold and area-weighted metrics (76.99\% cIoU and 85.52\% P@0.5), whereas $192\times192$ achieves the highest gIoU (79.82\%) and P@0.9 (63.47\%) while matching the Stage-1 fusion grid without extra resampling. Expanding the grid further to $256\times256$ degrades all five metrics (79.77\% gIoU and 76.70\% cIoU), as over-upsampling introduces fine-scale noise relative to the lightweight 0.51M correction head. Across both sweeps, FRAC maintains stable accuracy around our default setting ($\alpha=2.5$, $192\times192$), indicating low sensitivity to hyperparameter variations.

\subsection{Further Analysis}
\label{subsec:further_analysis}
We further analyze shared-error recovery, ground-truth-assisted oracle bounds across both benchmarks, pixel-level error transitions, boundary delineation, performance across target scales and anchor quality, and online inference efficiency on the DRSeg test set.

\subsubsection{Beyond Convex Evidence Fusion}
\begin{table}[!t]
\caption{Shared-error correction within predicted ROIs on DRSeg at a binarization threshold of 0.5 ($\times10^6$ pixels).}
\label{tab:common_errors}
\centering
\footnotesize
\setlength{\tabcolsep}{2pt}
\renewcommand{\arraystretch}{1.10}
\begin{tabular*}{0.98\columnwidth}{@{\extracolsep{\fill}}lccc@{}}
\toprule
Type & Shared Errors & Corrected & Rate (\%) \\
\midrule
FN & 12.914 & 1.190 & 9.21 \\
FP & 7.230 & 0.479 & 6.63 \\
All & 20.144 & 1.669 & 8.29 \\
\bottomrule
\end{tabular*}
\end{table}

When the global prediction and all three local hypotheses fall on the same incorrect side of the $0.5$ threshold at a pixel, their convex combination $P_A$ in~\eqref{eq:fusion_fusion} necessarily remains incorrect. To quantify recovery beyond this pointwise convex bound, we collect all ROI pixels where $\{P_0,C_g,C_l,C_d\}$ (and thus $P_A$) are simultaneously misclassified at $0.5$, and measure the pooled fraction corrected by FRAC across the test set.

As shown in Table~\ref{tab:common_errors}, FRAC repairs 9.21\% of shared false-negative (FN) pixels (1.190M) and 6.63\% of shared FP pixels (0.479M), recovering 1.669M shared-error pixels overall (8.29\%). By jointly using local RGB appearance $I^{\Omega}$, directional inter-candidate tendencies $\{D_i^{\mathrm{dir}}\}$, and surrounding spatial context, $\Phi_{\mathrm{corr}}$ infers signed logit updates that revise erroneous consensus beyond the reach of pointwise convex fusion.

\begin{table}[!t]
\caption{Ground-truth-assisted oracle analysis on DRSeg and RIS-LAD (\%).}
\label{tab:oracle}
\centering
\footnotesize
\setlength{\tabcolsep}{2pt}
\renewcommand{\arraystretch}{1.10}
\begin{tabular*}{0.98\columnwidth}{@{\extracolsep{\fill}}lcccc@{}}
\toprule
 & \multicolumn{2}{c}{DRSeg} & \multicolumn{2}{c}{RIS-LAD} \\
\cmidrule(lr){2-3}\cmidrule(lr){4-5}
Method & gIoU & cIoU & mIoU & oIoU \\
\midrule
Single-mask oracle & 80.72 & 78.40 & 56.00 & 61.68 \\
Pixel-level oracle & 84.26 & 81.93 & 61.75 & 72.37 \\
\bottomrule
\end{tabular*}
\end{table}

To further contextualize these gains within the candidate hypothesis space, we report two ground-truth-assisted upper bounds on both benchmarks in Table~\ref{tab:oracle}: a single-mask oracle selecting the highest-IoU mask per sample among $\{P_0,P_A,C_g,C_l,C_d\}$, and a pixel-level oracle selecting the best-matching prediction among $\{P_0,P_A,C_g,C_l,C_d\}$ at each pixel within $\Omega$ while keeping $P_0$ outside $\Omega$ (equivalently, the ground-truth-assisted upper bound of pointwise convex combination, since $P_A$ lies within the convex hull of $\{P_0,C_g,C_l,C_d\}$). Without ground-truth guidance, FRAC approaches the single-mask oracle within 0.90\% in gIoU on DRSeg (79.82\% vs.\ 80.72\%) and 0.96\% in mIoU on RIS-LAD (55.04\% vs.\ 56.00\%), closing 70.0\% and 72.2\% of the gap from the respective global baselines while also repairing 8.29\% of shared-error pixels beyond even this pixel-level convex bound, as detailed in Table~\ref{tab:common_errors}. Moreover, the wide gap between the single-mask and pixel-level oracles (+3.54\% gIoU on DRSeg, and +5.75\% mIoU and +10.69\% oIoU on RIS-LAD) shows substantial pixel-level complementarity across global and local hypotheses, validating the necessity of fine-grained local refinement.

\subsubsection{Error Correction and Boundary Refinement}
\begin{table}[!t]
\caption{Pixel transitions on DRSeg at a binarization threshold of 0.5 ($\times10^6$ pixels). Negative values indicate increases in errors.}
\label{tab:error_boundary}
\centering
\footnotesize
\setlength{\tabcolsep}{2pt}
\renewcommand{\arraystretch}{1.10}
\begin{tabular*}{0.98\columnwidth}{@{\extracolsep{\fill}}lcc@{}}
\toprule
Metric & Global $\to$ Fusion & Fusion $\to$ FRAC \\
\midrule
FN $\to$ TP & 0.929 & 1.986 \\
FP $\to$ TN & 1.676 & 1.640 \\
TP $\to$ FN & 0.682 & 0.799 \\
TN $\to$ FP & 0.876 & 2.571 \\
\midrule
Net FN reduction & 0.247 & 1.187 \\
Net FP reduction & 0.800 & $-0.931$ \\
Net error reduction & 1.047 & 0.256 \\
\bottomrule
\end{tabular*}
\end{table}

\begin{figure}[!t]
\centering
\includegraphics[width=0.98\columnwidth]{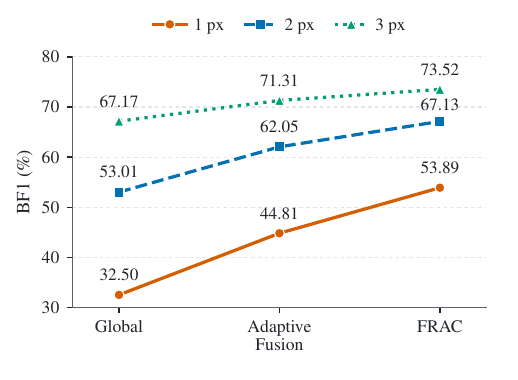}
\caption{Boundary F1 on DRSeg (\%). The curves compare three boundary matching tolerances across successive refinement stages, averaged over all 5,001 test samples at original image resolution.}
\label{fig:boundary_f1}
\end{figure}

\emph{Pixel-Level Error Correction.} In Table~\ref{tab:error_boundary}, we track pixel classification transitions at original image resolution, where FN$\to$TP (to true positive) and FP$\to$TN (to true negative) denote repaired errors and TP$\to$FN and TN$\to$FP denote newly introduced errors. The two stages exhibit clear functional complementarity, as adaptive fusion reduces both error types and predominantly suppresses FPs (0.800M net FP reduction), whereas residual correction primarily recovers missed foreground (1.187M net FN reduction), yielding a cumulative net reduction of 1.303M erroneous pixels (combining a 1.434M net FN reduction with a 0.131M net FP increase) across both stages. Although the residual stage shows an aggregate net FP increase of 0.931M pixels, anchor-quality disaggregation below reveals that roughly three-quarters of this increase originates from the 9.30\% severely mislocalized anchors ($\mathrm{IoU}<0.1$), whereas reliable anchors ($\mathrm{IoU}\geq0.7$) achieve net FP reduction together with foreground recovery.

\emph{Boundary Quality.} To evaluate contour accuracy directly, we report per-sample boundary F1 (BF1)~\cite{csurka2013bf1} in Fig.~\ref{fig:boundary_f1}, averaged over all 5,001 test samples at matching tolerances of 1, 2, and 3 pixels. Both stages consistently improve BF1 across all tolerances, with the largest gains under the strictest 1-pixel criterion, where adaptive fusion raises 1-pixel BF1 from 32.50\% to 44.81\% (+12.31\%), and residual correction lifts it further to 53.89\% (+9.08\%, or +21.39\% overall, compared with +14.12\% at 2 pixels and +6.35\% at 3 pixels). Together with the +7.26\% gain in P@0.9, this progression confirms that FRAC substantially sharpens fine object boundaries in low-altitude aerial scenes.

\subsubsection{Analysis of Target Scale, Anchor Quality, and Reliability}

\begin{figure}[!t]
\centering
\includegraphics[width=0.98\columnwidth]{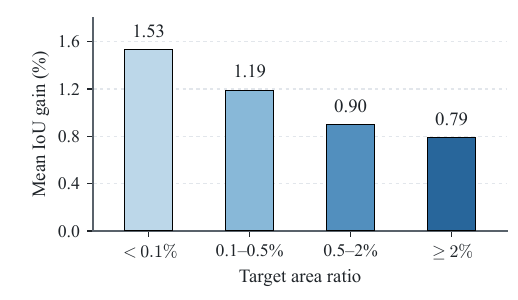}
\caption{Mean IoU improvement of FRAC over the fusion anchor on DRSeg stratified by ground-truth target area ratio.}
\label{fig:target_scale}
\end{figure}
\begin{figure}[!t]
\centering
\includegraphics[width=0.98\columnwidth]{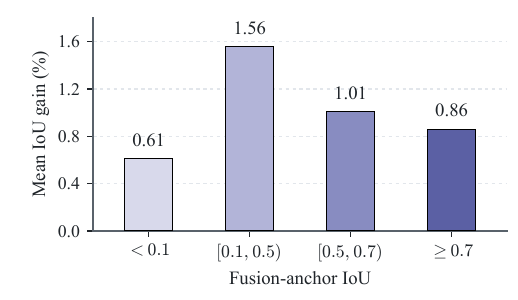}
\caption{Mean IoU improvement of FRAC over the fusion anchor on DRSeg stratified by fusion-anchor IoU.}
\label{fig:anchor_quality}
\end{figure}

\emph{Target Scale.} As shown in Fig.~\ref{fig:target_scale}, we observe positive mean IoU gains across all target-area strata, with larger improvements on smaller instances. Residual correction elevates mean IoU by 1.53\% on tiny targets ($<0.1\%$ image area, 24 samples) and 1.19\% on small targets ($0.1\%$--$0.5\%$, 545 samples), compared with 0.90\% for $0.5\%$--$2\%$ and 0.79\% for targets occupying at least $2\%$. Because boundary inaccuracies penalize small-object IoU disproportionately, these scale-dependent gains align directly with the fine-contour improvements in Fig.~\ref{fig:boundary_f1}.

\emph{Anchor Quality.} In Fig.~\ref{fig:anchor_quality}, we observe that the largest mean IoU gain (1.56\%) arises on moderately localized anchors with IoU in $[0.1,0.5)$, followed by 1.01\% in $[0.5,0.7)$. On reliable anchors with $\mathrm{IoU}\geq0.7$ (3,965 samples, 79.28\% of the test set), residual correction still delivers a 0.86\% mean IoU gain, improves 84.19\% of samples, and achieves a net reduction of approximately 0.10M FP pixels, confirming that $\Phi_{\mathrm{corr}}$ refines well-localized masks through bidirectional boundary trimming as well as foreground completion. Conversely, for the 465 severely inaccurate anchors ($\mathrm{IoU}<0.1$, 9.30\% of the test set), mean IoU rises modestly from 0.62\% to 1.23\% with 15.27\% of samples improved. This contrast underscores the effectiveness of relation-aware refinement when initial grounding provides a meaningful spatial reference.

\begin{figure}[!t]
\centering
\includegraphics[width=0.98\columnwidth]{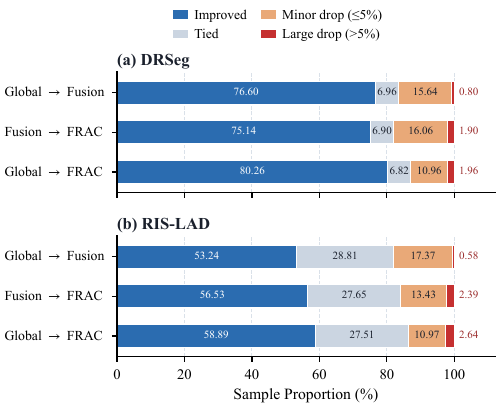}
\caption{Sample-level IoU change distribution across refinement stages on DRSeg ($N=5{,}001$) and RIS-LAD ($N=2{,}763$). Each horizontal bar partitions all test samples into improved, tied, minor drop ($\le 5\%$), and large drop ($> 5\%$, annotated on the right). Values are rounded to two decimal places, so row sums may differ from 100\% by 0.01\%.}
\label{fig:sample_reliability}
\end{figure}

\emph{Sample-Level Reliability.} In Fig.~\ref{fig:sample_reliability}, we summarize sample-level IoU transitions across both benchmarks. End-to-end from the global baseline to FRAC, 80.26\% of DRSeg samples (4,014 vs.\ 646 degraded) and 58.89\% of RIS-LAD samples (1,627 vs.\ 376 degraded, with 27.51\% tied) improve, corresponding to improved-to-degraded ratios of 6.21:1 and 4.33:1, respectively. Large drops exceeding 5\% remain low across both datasets at 1.96\% on DRSeg and 2.64\% on RIS-LAD. These high win-to-loss ratios show that FRAC's overall gains stem from consistent per-instance improvements rather than a handful of outliers. In addition, the low rate of severe degradations together with the 27.51\% tied fraction on RIS-LAD reflects the conservative protection of multi-level acceptance gating ($a_p, a_s$) and anchor-protection loss ($\mathcal{L}_{\mathrm{protect}}$). On benchmarks dominated by tiny targets (70.10\% below 0.5\% area) where local crops are prone to drift, FRAC actively refrains from aggressive updates and falls back to the reliable anchor when local evidence is uncertain.

\subsubsection{Computational Efficiency}
\begin{table}[!t]
\caption{Online inference efficiency on 200 DRSeg test samples.}
\label{tab:online_efficiency}
\centering
\footnotesize
\setlength{\tabcolsep}{2pt}
\renewcommand{\arraystretch}{1.10}
\begin{tabular*}{0.98\columnwidth}{@{\extracolsep{\fill}}lccc@{}}
\toprule
Method & \shortstack{Added Params\\(M)} & \shortstack{Latency\\(ms)} & \shortstack{Memory\\(GiB)} \\
\midrule
Global Baseline & 0.00 & 3,438.45 & 10.96 \\
Adaptive Fusion & 0.86 & 4,514.47 & 10.96 \\
FRAC & 1.37 & 4,519.23 & 10.96 \\
\bottomrule
\end{tabular*}
\end{table}

We benchmark online end-to-end inference without cached predictions across 200 DRSeg test samples on a single NVIDIA A100 GPU with batch size 1, BF16 backbone precision, and CUDA synchronization. In Table~\ref{tab:online_efficiency}, we report parameters added atop the frozen 4B foundation model, mean per-sample latency, and peak GPU memory. Reusing cached SAM~3 crop features across the three local semantic conditions keeps the local hypothesis generation and adaptive fusion stage to a 31.29\% latency increase over whole-image inference (far below $3\times$ re-encoding), while adding 0.86M parameters.

Building directly on the generated global and local evidence without additional foundation-model calls, $\Phi_{\mathrm{corr}}$ adds only 0.51M parameters (1.37M total, $\approx0.03\%$ of the frozen backbone) and increases mean end-to-end latency by just 4.76 ms (+0.11\% over adaptive fusion, or 31.43\% overall). Peak GPU memory remains unchanged at 10.96 GiB across all three stages because memory footprint is dominated by the shared 4B backbone, demonstrating that decoupling residual correction from evidence fusion delivers substantial boundary and high-overlap gains at negligible marginal cost. Compared with internal single-pass uncertainty gating~\cite{sun2026crobimu} or iterative latent-flow mask refinement~\cite{yang2026expert}, FRAC achieves bidirectional foreground recovery and boundary trimming in a single lightweight pass with only 4.76 ms of marginal latency and without modifying the frozen backbone.

\section{Conclusion}
\label{sec:conclusion}
To address the context--resolution trade-off and the inherent upper bound of pointwise convex mask fusion in low-altitude RRSIS, we proposed FRAC, a lightweight two-stage refinement framework built on a frozen vision--language foundation model with only 1.37M added parameters. By decoupling spatially adaptive global--local evidence fusion from relation-aware signed residual correction within a prediction-guided ROI, FRAC first reconciles complementary global and local cues into a reliable fusion anchor and then exploits structured hypothesis relations to perform bidirectional logit-space updates that repair shared errors beyond the reach of convex fusion. Experiments and diagnostic analyses on DRSeg and RIS-LAD show that FRAC achieves state-of-the-art performance, consistently advancing high-overlap segmentation, shared-error recovery, and fine boundary delineation at negligible marginal overhead. Operating directly on probability outputs and projected semantic embeddings without modifying the frozen backbone, FRAC offers a practical and lightweight refinement paradigm for foundation-model-based aerial referring segmentation.

\bibliographystyle{IEEEtran}
\bibliography{references}

\begin{thebibliography}{10}
\providecommand{\url}[1]{#1}
\csname url@samestyle\endcsname
\providecommand{\newblock}{\relax}
\providecommand{\bibinfo}[2]{#2}
\providecommand{\BIBentrySTDinterwordspacing}{\spaceskip=0pt\relax}
\providecommand{\BIBentryALTinterwordstretchfactor}{4}
\providecommand{\BIBentryALTinterwordspacing}{\spaceskip=\fontdimen2\font plus
\BIBentryALTinterwordstretchfactor\fontdimen3\font minus
  \fontdimen4\font\relax}
\providecommand{\BIBforeignlanguage}[2]{{%
\expandafter\ifx\csname l@#1\endcsname\relax
\typeout{** WARNING: IEEEtran.bst: No hyphenation pattern has been}%
\typeout{** loaded for the language `#1'. Using the pattern for}%
\typeout{** the default language instead.}%
\else
\language=\csname l@#1\endcsname
\fi
#2}}
\providecommand{\BIBdecl}{\relax}
\BIBdecl

\bibitem{yuan2024rrsis}
Z.~Yuan, L.~Mou, Y.~Hua, and X.~X. Zhu, ``{RRSIS}: Referring remote sensing
  image segmentation,'' \emph{IEEE Trans. Geosci. Remote Sens.}, vol.~62, pp.
  1--12, 2024.

\bibitem{huang2020cmpc}
S.~Huang \emph{et~al.}, ``Referring image segmentation via cross-modal
  progressive comprehension,'' in \emph{Proc. IEEE/CVF Conf. Comput. Vis.
  Pattern Recognit. (CVPR)}, 2020, pp. 10\,488--10\,497.

\bibitem{ke2026pixdlm}
S.~Ke \emph{et~al.}, ``{PixDLM}: A dual-path multimodal language model for
  {UAV} reasoning segmentation,'' in \emph{Proc. IEEE/CVF Conf. Comput. Vis.
  Pattern Recognit. (CVPR)}, 2026, pp. 26\,165--26\,175.

\bibitem{ye2026rislad}
K.~Ye, Y.~Luan, Z.~Chen, G.~Meng, P.~Dai, and L.~Cao, ``{RIS-LAD}: A benchmark
  and model for referring image segmentation in low-altitude drone imagery,''
  in \emph{Proc. AAAI Conf. Artif. Intell. (AAAI)}, vol.~40, 2026, pp.
  11\,937--11\,945.

\bibitem{yang2022lavt}
Z.~Yang, J.~Wang, Y.~Tang, K.~Chen, H.~Zhao, and P.~H.~S. Torr, ``{LAVT}:
  Language-aware vision transformer for referring image segmentation,'' in
  \emph{Proc. IEEE/CVF Conf. Comput. Vis. Pattern Recognit. (CVPR)}, 2022, pp.
  18\,155--18\,165.

\bibitem{liu2024rmsin}
S.~Liu \emph{et~al.}, ``Rotated multi-scale interaction network for referring
  remote sensing image segmentation,'' in \emph{Proc. IEEE/CVF Conf. Comput.
  Vis. Pattern Recognit. (CVPR)}, 2024, pp. 26\,658--26\,668.

\bibitem{lei2025fianet}
S.~Lei, X.~Xiao, T.~Zhang, H.-C. Li, Z.~Shi, and Q.~Zhu, ``Exploring
  fine-grained image-text alignment for referring remote sensing image
  segmentation,'' \emph{IEEE Trans. Geosci. Remote Sens.}, vol.~63, pp. 1--11,
  2025.

\bibitem{liu2025cadformer}
M.~Liu, X.~Jiang, and X.~Zhang, ``{CADFormer}: Fine-grained cross-modal
  alignment and decoding transformer for referring remote sensing image
  segmentation,'' \emph{IEEE J. Sel. Top. Appl. Earth Observ. Remote Sens.},
  vol.~18, pp. 14\,557--14\,569, 2025.

\bibitem{radford2021clip}
A.~Radford \emph{et~al.}, ``Learning transferable visual models from natural
  language supervision,'' in \emph{Proc. Int. Conf. Mach. Learn. (ICML)}, vol.
  139, 2021, pp. 8748--8763.

\bibitem{kirillov2023sam}
A.~Kirillov \emph{et~al.}, ``Segment anything,'' in \emph{Proc. IEEE/CVF Int.
  Conf. Comput. Vis. (ICCV)}, 2023, pp. 4015--4026.

\bibitem{lai2024lisa}
X.~Lai \emph{et~al.}, ``{LISA}: Reasoning segmentation via large language
  model,'' in \emph{Proc. IEEE/CVF Conf. Comput. Vis. Pattern Recognit.
  (CVPR)}, 2024, pp. 9579--9589.

\bibitem{yuan2025sa2va}
H.~Yuan \emph{et~al.}, ``{Sa2VA}: Marrying {SAM2} with {LLaVA} for dense
  grounded understanding of images and videos,'' arXiv preprint
  arXiv:2501.04001, 2025.

\bibitem{chen2025rsrefseg}
K.~Chen, J.~Zhang, C.~Liu, Z.~Zou, and Z.~Shi, ``{RSRefSeg}: Referring remote
  sensing image segmentation with foundation models,'' in \emph{Proc. IEEE Int.
  Geosci. Remote Sens. Symp. (IGARSS)}, 2025, pp. 1070--1074.

\bibitem{jing2021locate}
Y.~Jing, T.~Kong, W.~Wang, L.~Wang, L.~Li, and T.~Tan, ``Locate then segment: A
  strong pipeline for referring image segmentation,'' in \emph{Proc. IEEE/CVF
  Conf. Comput. Vis. Pattern Recognit. (CVPR)}, 2021, pp. 9858--9867.

\bibitem{chen2026rsrefseg2}
K.~Chen, C.~Liu, B.~Chen, J.~Zhang, Z.~Zou, and Z.~Shi, ``{RSRefSeg 2}:
  Decoupling referring remote sensing image segmentation with foundation
  models,'' \emph{IEEE Trans. Geosci. Remote Sens.}, vol.~64, pp. 1--20, 2026.

\bibitem{chen2019glnet}
W.~Chen, Z.~Jiang, Z.~Wang, K.~Cui, and X.~Qian, ``Collaborative global-local
  networks for memory-efficient segmentation of ultra-high resolution images,''
  in \emph{Proc. IEEE/CVF Conf. Comput. Vis. Pattern Recognit. (CVPR)}, 2019,
  pp. 8924--8933.

\bibitem{huynh2021magnet}
C.~Huynh, A.~T. Tran, K.~Luu, and M.~Hoai, ``Progressive semantic
  segmentation,'' in \emph{Proc. IEEE/CVF Conf. Comput. Vis. Pattern Recognit.
  (CVPR)}, 2021, pp. 16\,750--16\,759.

\bibitem{yu2023globallocal}
S.~Yu, P.~H. Seo, and J.~Son, ``Zero-shot referring image segmentation with
  global-local context features,'' in \emph{Proc. IEEE/CVF Conf. Comput. Vis.
  Pattern Recognit. (CVPR)}, 2023, pp. 19\,456--19\,465.

\bibitem{liu2025hybrid}
T.~Liu and S.~Li, ``Hybrid global-local representation with augmented spatial
  guidance for zero-shot referring image segmentation,'' in \emph{Proc.
  IEEE/CVF Conf. Comput. Vis. Pattern Recognit. (CVPR)}, 2025, pp.
  29\,634--29\,643.

\bibitem{sun2026crobimu}
Y.~Sun, Z.~Dong, H.~Jiang, T.~Liu, and Y.~Gu, ``{CroBIM-U}: Uncertainty-driven
  referring remote sensing image segmentation,'' \emph{IEEE Trans. Geosci.
  Remote Sens.}, vol.~64, pp. 1--15, 2026.

\bibitem{mi2025glmsin}
W.~Mi \emph{et~al.}, ``{GL-MSIN}: A global--local hierarchical multiscale
  interaction network for referring remote sensing image segmentation,''
  \emph{IEEE J. Sel. Top. Appl. Earth Observ. Remote Sens.}, vol.~18, pp.
  27\,193--27\,207, 2025.

\bibitem{cheng2020cascadepsp}
H.~K. Cheng, J.~Chung, Y.-W. Tai, and C.-K. Tang, ``{CascadePSP}: Toward
  class-agnostic and very high-resolution segmentation via global and local
  refinement,'' in \emph{Proc. IEEE/CVF Conf. Comput. Vis. Pattern Recognit.
  (CVPR)}, 2020, pp. 8887--8896.

\bibitem{ding2021vlt}
H.~Ding, C.~Liu, S.~Wang, and X.~Jiang, ``Vision-language transformer and query
  generation for referring segmentation,'' in \emph{Proc. IEEE/CVF Int. Conf.
  Comput. Vis. (ICCV)}, 2021, pp. 16\,321--16\,330.

\bibitem{wang2022cris}
Z.~Wang \emph{et~al.}, ``{CRIS}: {CLIP}-driven referring image segmentation,''
  in \emph{Proc. IEEE/CVF Conf. Comput. Vis. Pattern Recognit. (CVPR)}, 2022,
  pp. 11\,686--11\,695.

\bibitem{yue2024asda}
P.~Yue \emph{et~al.}, ``Adaptive selection based referring image
  segmentation,'' in \emph{Proc. ACM Int. Conf. Multimedia (ACM MM)}, 2024, pp.
  1101--1110.

\bibitem{nguyen2025vatex}
H.~Nguyen-Truong, E.-R. Nguyen, T.-A. Vu, M.-T. Tran, B.-S. Hua, and S.-K.
  Yeung, ``Vision-aware text features in referring image segmentation: From
  object understanding to context understanding,'' in \emph{Proc. IEEE/CVF
  Winter Conf. Appl. Comput. Vis. (WACV)}, 2025, pp. 4988--4998.

\bibitem{zhang2026stdnet}
T.~Zhang \emph{et~al.}, ``Referring remote sensing image segmentation via
  multiscale spatially-guided joint prediction,'' \emph{IEEE J. Sel. Top. Appl.
  Earth Observ. Remote Sens.}, vol.~19, pp. 2796--2811, 2026.

\bibitem{li2025sbanet}
K.~Li, G.~Vosselman, and M.~Y. Yang, ``Scale-wise bidirectional alignment
  network for referring remote sensing image segmentation,'' \emph{ISPRS J.
  Photogramm. Remote Sens.}, vol. 226, pp. 350--363, 2025.

\bibitem{dong2026crobim}
Z.~Dong, Y.~Sun, T.~Liu, W.~Zuo, and Y.~Gu, ``Cross-modal bidirectional
  interaction model for referring remote sensing image segmentation,''
  \emph{Sci. China Inf. Sci.}, vol.~69, p. 212103, 2026.

\bibitem{ren2024pixellm}
Z.~Ren \emph{et~al.}, ``{PixelLM}: Pixel reasoning with large multimodal
  model,'' in \emph{Proc. IEEE/CVF Conf. Comput. Vis. Pattern Recognit.
  (CVPR)}, 2024, pp. 26\,364--26\,373.

\bibitem{zhou2026samtok}
Y.~Zhou \emph{et~al.}, ``{SAMTok}: Representing any mask with two words,'' in
  \emph{Proc. IEEE/CVF Conf. Comput. Vis. Pattern Recognit. (CVPR)}, 2026, pp.
  37\,852--37\,863.

\bibitem{carion2026sam3}
N.~Carion \emph{et~al.}, ``{SAM 3}: Segment anything with concepts,'' in
  \emph{Proc. Int. Conf. Learn. Represent. (ICLR)}, 2026.

\bibitem{li2025segearth}
K.~Li \emph{et~al.}, ``{SegEarth-R1}: Geospatial pixel reasoning via large
  language model,'' arXiv preprint arXiv:2504.09644, 2025.

\bibitem{lv2026resap}
N.~Lv \emph{et~al.}, ``{ReSaP}: Reasoning-enhanced and scale-aware prompting
  for referring remote sensing image segmentation,'' \emph{IEEE J. Sel. Top.
  Appl. Earth Observ. Remote Sens.}, vol.~19, pp. 8372--8383, 2026.

\bibitem{tang2026firm}
W.~Tang \emph{et~al.}, ``{FIRM}: Fine-grained intra-token representation of
  masks for remote sensing reasoning segmentation,'' arXiv preprint
  arXiv:2608.13980, 2026.

\bibitem{lu2026deco}
X.~Lu \emph{et~al.}, ``{DeCo}: Efficient decouple-to-couple learning for
  multi-task visual grounding,'' arXiv preprint arXiv:2609.24409, 2026.

\bibitem{chen2026dronesegedit}
D.~Chen, L.~Xin, and J.~Wei, ``{DroneSegEdit}: Adapting pretrained generative
  editors for {UAV} segmentation with language-grounded verification,'' arXiv
  preprint arXiv:2611.13890, 2026.

\bibitem{chen2024rsprompter}
K.~Chen \emph{et~al.}, ``{RSPrompter}: Learning to prompt for remote sensing
  instance segmentation based on visual foundation model,'' \emph{IEEE Trans.
  Geosci. Remote Sens.}, vol.~62, pp. 1--17, 2024.

\bibitem{kirillov2020pointrend}
A.~Kirillov, Y.~Wu, K.~He, and R.~Girshick, ``{PointRend}: Image segmentation
  as rendering,'' in \emph{Proc. IEEE/CVF Conf. Comput. Vis. Pattern Recognit.
  (CVPR)}, 2020, pp. 9796--9805.

\bibitem{jiao2024permutohedral}
L.~Jiao, L.-Z. Huo, C.~Hu, P.~Tang, and Z.~Zhang, ``Permutohedral refined
  {UNet}: Bilateral feature-scalable segmentation network for edge-precise
  cloud and shadow detection,'' \emph{IEEE J. Sel. Top. Appl. Earth Observ.
  Remote Sens.}, vol.~17, pp. 10\,468--10\,489, 2024.

\bibitem{chen2025baafn}
J.~Chen, S.~Xu, and Y.~Zheng, ``{BaAFN}: A boundary-aware attention fusion
  network for remote sensing semantic segmentation,'' \emph{IEEE J. Sel. Top.
  Appl. Earth Observ. Remote Sens.}, vol.~18, pp. 20\,914--20\,928, 2025.

\bibitem{yang2026expert}
B.~Yang, M.~Peng, Z.~Zhang, J.~Gong, and M.~Zhang, ``Expert-instruction and
  quality-assessment guided refinement of binary geo-entity masks via latent
  rectified flow,'' \emph{IEEE J. Sel. Top. Appl. Earth Observ. Remote Sens.},
  vol.~19, pp. 36\,796--36\,811, 2026.

\bibitem{bai2025qwen3vl}
S.~Bai \emph{et~al.}, ``{Qwen3-VL} technical report,'' arXiv preprint
  arXiv:2511.21631, 2025.

\bibitem{perez2018film}
E.~Perez, F.~Strub, H.~de~Vries, V.~Dumoulin, and A.~Courville, ``{FiLM}:
  Visual reasoning with a general conditioning layer,'' in \emph{Proc. AAAI
  Conf. Artif. Intell. (AAAI)}, vol.~32, 2018, pp. 3942--3951.

\bibitem{bengio2013ste}
Y.~Bengio, N.~L{\'e}onard, and A.~Courville, ``Estimating or propagating
  gradients through stochastic neurons for conditional computation,'' arXiv
  preprint arXiv:1308.3432, 2013.

\bibitem{hu2022lora}
E.~J. Hu \emph{et~al.}, ``{LoRA}: Low-rank adaptation of large language
  models,'' in \emph{Proc. Int. Conf. Learn. Represent. (ICLR)}, 2022.

\bibitem{loshchilov2019adamw}
I.~Loshchilov and F.~Hutter, ``Decoupled weight decay regularization,'' in
  \emph{Proc. Int. Conf. Learn. Represent. (ICLR)}, 2019.

\bibitem{csurka2013bf1}
G.~Csurka, D.~Larlus, and F.~Perronnin, ``What is a good evaluation measure for
  semantic segmentation?'' in \emph{Proc. Brit. Mach. Vis. Conf. (BMVC)}, 2013,
  pp. 32.1--32.11.

\end{thebibliography}

\end{document}